%% file: main.tex
\documentclass[11pt]{article}
\usepackage{acl}
\usepackage[T1]{fontenc}
\usepackage[utf8]{inputenc}
\usepackage{times,latexsym,microtype,graphicx,booktabs,amsmath}
\IfFileExists{fontawesome5.sty}{\usepackage{fontawesome5}}{}
\newcommand{\layout}[1]{\textsf{#1}}
\title{JevPTS: Prefill Time Scaling for System-1 Decision Models}

\author{
  \textbf{Yuheng Lu}$^{1}$ ,
  \textbf{Zeming Liu}$^{1\dagger}$,
  \textbf{Zeyang lei}$^{2}$,
  \textbf{Yunhong Wang}$^{1}$,
  \textbf{Haifeng Wang}$^{3}$,\\
  $^{1}$School of Computer Science and Engineering, Beihang University, Beijing, China.\\
  $^{2}$Tsinghua University, Beijing, China. $^{3}$Baidu Inc., Beijing, China.\\
   \texttt{luyuh@buaa.edu.cn, zmliu@buaa.edu.cn}\quad \textsuperscript{$\dagger$}Corresponding author
}

\begin{document}
\maketitle
\input{section/0_abstract}

\input{section/intro_new}
\input{section/2_related_works}
\input{section/3_preliminaries}
\input{section/4_method}
\input{section/5_experiments}
\input{section/6_understanding}
\input{section/7_conclusion}

\bibliography{custom}
\input{section/appendix}
\end{document}

%% file: section/0_abstract.tex
\begin{abstract}

Jev represents an emerging class of System-1 decision models that produce probability distributions over a fixed set of options in a single forward pass, with test-time scaling a promising avenue for improving decision quality. %
However, existing test-time scaling methods typically rely on layer looping, explicit reasoning token generation, or repeated calls, thereby compromising the single-pass and fixed-depth inference paradigm. In this paper, we identify \textbf{prefill-time scaling (PTS)} as an effective yet underexplored axis for scaling System-1 decision models, which increases computation during prefill while preserving both single-pass execution and fixed-depth inference. 
Building on this insight, we propose \textbf{JevPTS}, a training-free method that enables models to reread decision-relevant input fields without generating additional tokens, followed by a single final readout, improving 29 out of 32 evaluation scores over the native input layout. %
To further strengthen models' ability to leverage PTS, we introduce \textbf{JevPTS-Adaptation}, which uses mixed-budget training to achieve 90.48\% on JevBench, outperforming all evaluated baselines. 
Furthermore, we propose \textbf{JevPTS-Gating}, which substantially improves token efficiency.
Finally, layerwise analyses provide evidence that repeated reading facilitates cross-copy evidence integration and enables later layers to revise potentially erroneous intermediate representations.
\footnote{Our code and data will be publicly available.}
\end{abstract}

%% file: section/intro_new.tex
\section{Introduction}
\label{sec:introduction}

\begin{figure*}[t]
\centering
\includegraphics[width=\textwidth]{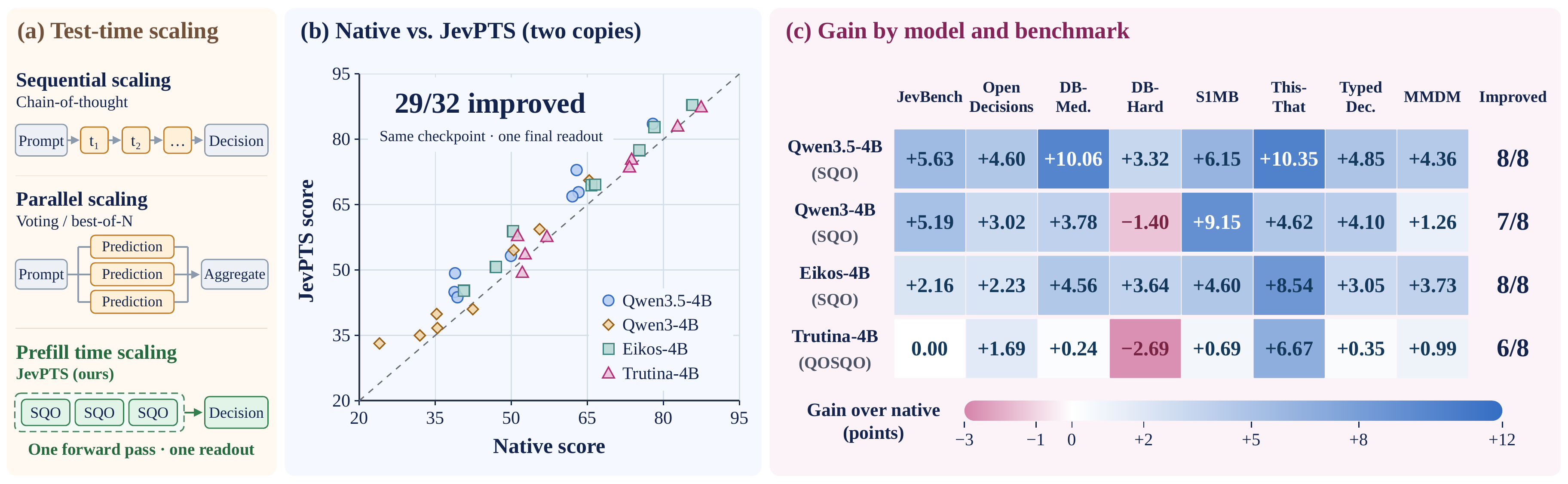}
\caption{(a) Three approaches to test-time scaling.  Chain-of-thought generates tokens sequentially, voting or best-of-$N$ combines or selects predictions, and JevPTS repeats the input during prefill in a single readout. (b) Each point compares the native input with two complete copies (\layout{SQOSQO}) on the same benchmark. The diagonal marks equal scores. (c) The heatmap gives the corresponding differences in each benchmark's native metric (Table~\ref{tab:main}). DecisionBench medium and hard are shown separately.}
\label{fig:intro_native_gain}
\end{figure*}

Jev-style System-1 decision models leverage the language understanding capabilities of pretrained LLMs to directly produce probability distributions over a predefined set of options, without generating intermediate reasoning or answer text~\citep{zhang2026anyjev,geuter2026releasing,weng2026trutina,vicentino2026eikos}. This formulation provides a single-pass alternative to conventional generation-based decision-making, offering both a direct decision and its associated probability distribution for downstream use~\citep{wu2026decisionrank,li2026judge}. Despite their efficient inference paradigm, improving the decision quality of System-1 models remains an important research objective, particularly for applications that require reliable decisions at scale.

Recent work has explored test-time scaling as a means of improving System-1 decision quality by allocating additional inference computation~\citep{gan2026sansi,weng2026trutina,ding2026thinkjev,li2026jevcascade,stambler2026pyes}. Existing approaches explore several forms of additional computation, including increased inference depth, intermediate reasoning generation, and multiple model calls guided by decision probabilities. These methods extend the computation involved in producing a decision, but also introduce additional inference stages, token generation, or model executions. This line of research primarily expands computation beyond the original single-pass readout, leaving the potential of scaling computation within the prefill stage relatively unexplored.

We investigate this alternative through \emph{prefill time scaling} (PTS), a test-time computation paradigm that increases prefill computation through structured repetition of input evidence. Owing to the causal attention structure of decoder-only Transformers, in the standard state--question--options layout, state tokens precede the question and candidate options and therefore cannot attend to this subsequent decision context. We study layouts that place additional copies of the state after the question and options, enabling these copies to be processed with access to the complete decision context. In this way, PTS provides additional context-conditioned processing of the same evidence within the prefill stage, while preserving the model's native depth and probability-based decision readout without generating intermediate reasoning text.

We instantiate PTS in \textbf{JevPTS}, a training-free method that scales prefill computation through structured input repetition. Across seven benchmarks, a layout with two complete copies improves over the native layout in 29 of 32 comparisons (Figure~\ref{fig:intro_native_gain}) and outperforms existing System-1 test-time scaling methods. We further investigate how to improve the utilization and allocation of prefill computation. Specifically, \textbf{JevPTS-Adaptation} employs mixed-budget training to improve the model's ability to exploit different repetition budgets, while \textbf{JevPTS-Gating} introduces a training-free mechanism to control repetition and improve token efficiency. 
Finally, to characterize the computational behavior of PTS, we conduct attention- and layerwise analyses of information integration across copies and decision prediction changes across layers. We further extend repetition from the entire state to individual semantic fields, systematically examining how field selection, ordering, and repetition budgets affect scaling effectiveness.

Our contributions are summarized as follows:
\begin{itemize}

\item We formulate and systematically investigate \emph{prefill time scaling} (PTS) as an additional axis of test-time computation for System-1 decision models. By introducing structured input repetition, PTS expands prefill computation while preserving the model's native depth and probability-based readout.

\item We propose three complementary methods for exploiting PTS. \textbf{JevPTS} provides training-free prefill scaling through structured input repetition; \textbf{JevPTS-Adaptation} improves the model's ability to utilize different repetition budgets through mixed-budget training; and \textbf{JevPTS-Gating} controls repetition without additional training to improve token efficiency.

\item We conduct extensive empirical and mechanistic analyses to characterize PTS. Our attention- and layerwise studies investigate information integration across repeated copies and decision prediction changes across layers. We further explore semantic-field-level selective repetition, examining the effects of field selection, ordering, and repetition budgets.

\end{itemize}

%% file: section/2_related_works.tex
\section{Related Work}
\label{sec:related_work}

\subsection{System-1 Decision Models}

System-1 decision models return probabilities over a declared option set without autoregressive answer generation. Several approaches extract this capability from pretrained language models. LLM-as-Jev combines an architecture-preserving readout with optional fine-tuning and KL anchors for retaining generation behavior \citep{li2026llmasjev}. Jeff trains LoRA adapters and a decision head initialized from the language model head \citep{geuter2026releasing}, while Eikos releases decision-tuned checkpoints and their training data \citep{vicentino2026eikos}. Trutina retains a letter-token readout and trains intermediate exits to predict its final option distribution \citep{weng2026trutina}. Prior work also uses multiple techniques, including cyclic rotation averaging, prior adjustment, and balanced comparison of shortlisted candidates, to mitigate label and positional biases and improve decision reliability \citep{zhang2026anyjev,huang2026consider}. Applications such as using a System-1 model as a judge, using Jev in robotics, and distilling Jev into a small model to evaluate chess positions further highlight the application potential of the System-1 model~\citep{li2026judge,ma2026fastjev,sadoun2026probabilities}. However, how to effectively improve the performance of an already trained model in a training-free manner while preserving the advantages of System-1 models remains an open question.

\subsection{Test-Time Scaling for Decision Models}

In generative models, additional test-time computation can be traded for improved performance\citep{wang2023selfconsistency,snell2025scaling}. Although System-1 models do not perform autoregressive generation, they can also allocate extra computation along several distinct axes during inference.

\paragraph{Loop and reasoning tokens.}
For model looping, SanSi spends its budget on recurrent depth, applies the same layers repeatedly to update the hidden state, and supervises the option distribution after each loop \citep{gan2026sansi}, while LEV learns a stopping rule over loop depths \citep{song2026lev}. For reasoning tokens, ThinkJev automatically routes between direct probability readout and chain-of-thought generation \citep{ding2026thinkjev}, while related hybrid models learn when generating a rationale is worth its cost \citep{yu2026value}. However, the loops and reasoning introduced by these methods undermine System-1 model's advantages of being non-autoregressive and having stable decision time.

\paragraph{Cascades and search.}
For cascades, JevCascade studies restricted candidate sets and finds that confidence-based routing outperforms uniform re-querying at matched cost \citep{li2026jevcascade}. For search, P(Yes) explores answer edits using the probability that a frozen model judges each proposal correct \citep{stambler2026pyes}. However, these methods require multiple calls for a final decision, which weakens the single-call advantage of the System-1 model.

\subsection{Prompt Repetition and Prefill Scaling}

Prompt repetition improves ordinary language models by presenting the query again during prefill \citep{leviathan2025repetition}, while PartRep learns a gate for selecting individual prompt tokens to repeat \citep{widjaja2026partrep}. Trutina takes an initial step toward prefill scaling in System-1 models by placing the question and options on both sides of the state \citep{weng2026trutina}. However, the underlying mechanisms of prefill scaling, semantic-field-level computation allocation, and training for improved scaling capability remain underexplored in System-1 decision models.

%% file: section/3_preliminaries.tex
\section{Preliminaries}
\begin{figure*}[t]
\centering
\includegraphics[width=\textwidth]{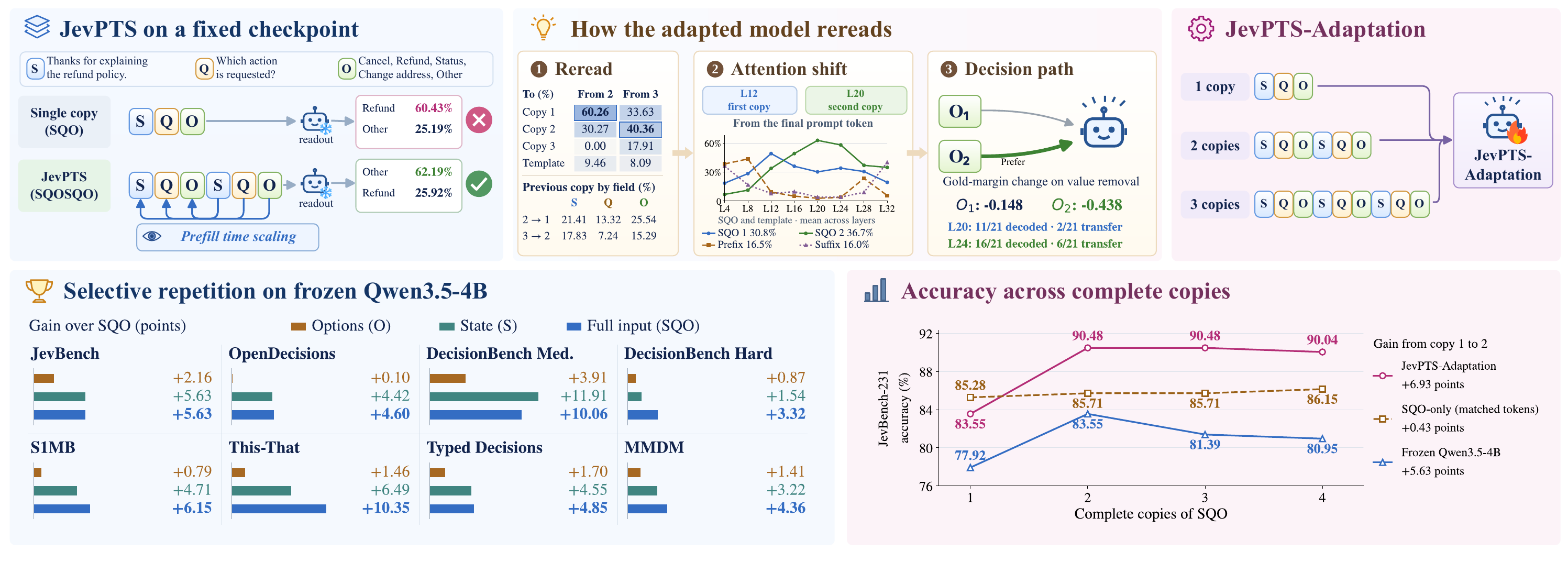}
\caption{JevPTS and mixed-copy adaptation. At left, a customer thanks an agent for explaining the refund policy. The adapted model chooses \emph{refund} with one copy and \emph{other} with two. The panel shows the two leading options from the five-way readout; the probability of \emph{other}, the correct answer, rises from 25.19\% to 62.19\%. The center panels trace attention and decision changes on JevBench. In a four-copy prompt, copies two and three each attend most to the preceding copy, with equal weight for S, Q and O as queries (Figure~\ref{fig:rq1_fields}a). In a two-copy prompt, the final prompt token divides its attention among both copies and the template prefix and suffix. The decision-state swaps and option-value removals use separate interventions (Section~\ref{sec:understanding}). At bottom left, bars compare appending O, S or SQO to the frozen Qwen3.5-4B input. At bottom right, JevBench-231 accuracy is measured from one to four complete copies for the frozen base, the token-matched SQO-only adapter and JevPTS-Adaptation. All panels use the released option order.}
\label{fig:method_overview}
\end{figure*}
\subsection{System-1 Decision-Making}
A typed decision consists of a state $S$, a question $Q$, and a finite set of described options $O=(o_1,\ldots,o_m)$. A renderer assigns each option \(o_i\) a response token \(t_i\) and formats the request for a frozen readout. Let $z_i$ be the score assigned to the token $t_i$, after mapping the token back to option identities. The decision distribution is
\begin{equation}
p_\theta(o_i\mid x)=\frac{\exp z_i}{\sum_{j=1}^m\exp z_j}.
\end{equation}
Here $x$ is the rendered input. The model selects the option with highest probability. In the letter-readout setting, all $z_i$ come from the next-token logits at the final input position. 

Let $T_k(S,Q,O)$ render $k$ complete copies of $SQO$, with $k=1$ the baseline. We study $p_\theta(\cdot\mid T_k)$ as the tokenized length $L_k$ increases. 

%% file: section/4_method.tex
\section{Scaling System-1 LLMs through Prefill Computation}
\label{sec:method}

\subsection{What a Second Copy Makes Accessible}
In Figure~\ref{fig:method_overview}, the customer writes, “Your refund policy is clearer now. Thanks for explaining it.” In the usual \layout{SQO} layout, a causal decoder encodes the word \emph{refund} before it sees the instruction “Select the primary requested action.” At the final readout the model can attend to all three fields, but the state-token representations were computed without the question. A second copy changes this dependency. When encoding \emph{refund} again, the model can attend to the instruction and to the definition of \emph{other}: none of the listed actions is requested. With one copy, the adapted model selects \emph{refund} (60.43\%); with two, it selects \emph{other} (62.19\%). This example indicates that letting the State attend back to the Question and the Options helps the model make decisions.

\subsection{JevPTS: Training-Free Prefill Scaling}
We propose a simple method that exploits this property. JevPTS places $k$ complete copies of the state, question and options inside a single request. With $k=2$, the field sequence is \layout{SQOSQO}. The model processes the resulting input in one forward pass at its original depth and returns $p_\theta(\cdot\mid T_k)$ at the final position. The additional computation comes from encoding more input positions.

Selective repetition lets us vary which fields receive that computation. Appending only the state (\layout{S}) or options (\layout{O}) gives these fields a second reading. We use complete copies as the common scaling rule across checkpoints and compare these alternatives to identify which fields contribute to a decision.

\subsection{JevPTS-Adaptation: Training across Prefill Budgets}
We further propose a training method that strengthens the model's PTS capability. We assign each training record one copy count $k_i\in\{1,2,3\}$, balancing the three counts across the epoch. Each record appears once with its original target option distribution $q_i$. Thus the same checkpoint encounters several prefill budgets while receiving one supervised decision per record. For $x_i=T_{k_i}(S_i,Q_i,O_i)$ we minimize
\begin{equation}
\mathcal L=-\frac{1}{N}\sum_{i=1}^{N}\sum_{j=1}^{m_i}
q_{ij}\log p_\theta(o_{ij}\mid x_i).
\end{equation}
At test time we vary $k$ with the adapter fixed. To separate exposure to multiple layouts from the amount of supervision or input computation, Section~\ref{sec:adaptation_results} compares the mixture with single-copy training under each budget constraint.

\subsection{JevPTS-Gating: A Training-Free Gating Method}
To improve token efficiency, JevPTS-Gating uses two full copies (\layout{SQOSQO}) when the single-copy prompt has fewer than 1,024 tokens and repeats only the question and options (\layout{QOSQO}) otherwise.

%% file: section/5_experiments.tex
\section{Experiments}
\label{sec:experiments}

\begin{table*}[t]
\centering\footnotesize
\setlength{\tabcolsep}{1.7pt}
\begin{tabular*}{\textwidth}{@{\extracolsep{\fill}}llrrrrrrrr@{}}
\toprule
 & & & & \multicolumn{2}{c}{DecisionBench} & & & & \\
\cmidrule(lr){5-6}
Method & Input & \shortstack[r]{Jev\\Bench} & \shortstack[r]{Open\\Decisions} & Med. & Hard & S1MB & \shortstack[r]{This-\\That} & \shortstack[r]{Typed\\Decisions} & MMDM\\
\midrule
Qwen3.5-4B & \layout{SQO} & 77.92 & 63.25 & 62.87 & 49.92 & 38.79 & 38.89 & 62.05 & 39.37 \\
Qwen3.5-4B & \layout{QOSQO} & 80.52 & 63.89 & 69.79 & 50.60 & 39.86 & 43.16 & 65.65 & 40.19 \\
Qwen3-4B & \layout{SQO} & 65.37 & 31.95 & 55.58 & 42.40 & 23.98 & 35.26 & 50.45 & 35.41 \\
Qwen3-4B & \layout{QOSQO} & 71.86 & 30.79 & 58.86 & 41.83 & 29.30 & 35.09 & 50.80 & 34.77 \\
Eikos-4B & \layout{SQO} & 85.71 & 75.25 & 78.21 & 65.80 & 40.63 & 50.35 & 66.55 & 46.95 \\
Trutina-4B & \layout{QOSQO} & 87.45 & 73.73 & 82.81 & 52.16 & 57.00 & 51.23 & 73.30 & 52.71 \\
\midrule
Qwen3.5-PTS & \layout{SQOSQO} & 83.55 & 67.85 & 72.94 & 53.24 & 44.94 & 49.24 & 66.90 & 43.73 \\
Qwen3-PTS & \layout{SQOSQO} & 70.56 & 34.97 & 59.35 & 41.00 & 33.13 & 39.88 & 54.55 & 36.67 \\
Eikos-PTS & \layout{SQOSQO} & \textbf{87.88} & \textbf{77.48} & 82.77 & \textbf{69.44} & 45.23 & \textbf{58.89} & 69.60 & 50.68 \\
Trutina-PTS & \layout{SQOSQO} & 87.45 & 75.42 & \textbf{83.05} & 49.47 & \textbf{57.69} & 57.89 & \textbf{73.65} & \textbf{53.70} \\
\bottomrule
\end{tabular*}
\caption{Training-free prefill scaling on seven benchmarks. Eikos and Trutina use their default field orders. Each PTS row uses two complete copies with the same checkpoint and readout rule. Scores use native metrics (higher is better), with the highest score per column in bold. JevBench uses 231 public questions, S1MB uses the fixed 2,690-question sample, and MMDM accuracy covers 4,745 hard targets.}
\label{tab:main}
\end{table*}

\subsection{Experimental Setup}
\paragraph{Benchmarks.}
We evaluate JevPTS and JevPTS-Adaptation across seven benchmarks using their native metrics, including average accuracy on the 231 public JevBench questions \citep{benchmarkheaven2026jevbench}, capability on OpenDecisions \citep{geuter2026releasing}, state-macro accuracy on the medium and hard splits of DecisionBench \citep{akhila2026decisionbench}, performance on the full designated evaluation sets of This-That \citep{cheng2026thisthat} and Typed Decisions \citep{localllama2026typeddecisions}, and accuracy over all 4,745 hard targets on MMDM \citep{shen2026mmdm}. For the English release of S1MB \citep{tateno2026s1mb}, we use a fixed sample of 2,690 questions grouped by state.

\paragraph{Baselines.}
For JevPTS, we use 4B-scale models for experiments, including the general-purpose models Qwen3-4B \citep{yang2025qwen3} and Qwen3.5-4B \citep{qwenteam2026qwen35}, as well as the trained System-1 models Eikos-4B \citep{vicentino2026eikos} and Trutina-4B \citep{weng2026trutina}. For JevPTS-Adaptation, following Eikos-4B and Trutina-4B, we select Qwen3.5-4B as the base model. We attach and train LoRA adapters on its text decoder with rank 64, scale 128, dropout 0.05, learning rate \(10^{-4}\), and an effective batch size of 32. The output head remains frozen.

\paragraph{Data.}
To ensure a reliable comparison, following Eikos, all training controls use exactly the same 22,367 cleaned Eikos examples, with rationale fields removed to eliminate additional confounding factors (Appendix~\ref{app:data}).

\subsection{JevPTS: Main Results}
\paragraph{JevPTS Demonstrates Strong Generality.}
As shown in Table~\ref{tab:main}, the training-free JevPTS with two complete copies improves over the native layout in 29 of 32 checkpoint–evaluation comparisons, demonstrating broad applicability. Both Qwen3.5-4B and Eikos improve in all eight columns. For example, Qwen3.5-4B rises from 62.87 to 72.94 on the medium split of DecisionBench. Compare JevPTS with the sandwich layout (\layout{QOSQO}), JevPTS leads in all eight Qwen3.5-4B columns and six of the eight Qwen3-4B columns (Table~\ref{tab:main}), demonstrating the stronger performance of JevPTS.

\paragraph{Model post-training modulates JevPTS efficacy}
Eikos was trained with the conventional SQO layout, whereas Trutina natively uses the unconventional QOSQO layout for both training and inference, while they both use Qwen3.5-4B as the backbone. The results suggest that training with the QOSQO layout may constrain the model's intrinsic PTS scaling capability. Before applying JevPTS, Trutina outperformed Eikos in 6 of 8 evaluations. After applying JevPTS, Eikos overtook it on JevBench (85.71 to 87.88) and This-That (50.35 to 58.89), while Trutina’s score on JevBench remained unchanged and it showed a negative gain on DecisionBench hard (52.16 to 49.47).

\begin{table*}[t]
\centering\footnotesize
\setlength{\tabcolsep}{1.8pt}
\newcommand{\gainstripwidth}{142pt}
\newcommand{\gainstrip}[1]{\raisebox{-2.6pt}{\includegraphics[page=#1,width=\gainstripwidth]{fig/adapter_gain_strips.pdf}}}
\begin{tabular*}{\textwidth}{@{\extracolsep{\fill}}lrrrrrrrrrr@{}}
\toprule
& \multicolumn{3}{c}{\textcolor[HTML]{B42D76}{$\bullet$} \shortstack{JevPTS-\\Adaptation}}
& \multicolumn{3}{c}{\textcolor[HTML]{996016}{\setlength{\fboxsep}{0pt}\fbox{\rule{0pt}{3pt}\rule{3pt}{0pt}}} \shortstack{SQO\\equal tokens}}
& \multicolumn{3}{c}{\textcolor[HTML]{408581}{$\triangle$} \shortstack{SQO\\equal exposures}}
& \multicolumn{1}{r@{}}{\shortstack[r]{%
\makebox[80pt]{\scriptsize Two-copy performance}\makebox[62pt]{\scriptsize Rereading gain}\\
\makebox[52pt]{vs.\ best}\makebox[28pt]{Best $2\times$}\makebox[62pt]{$2\times$ minus $1\times$}}} \\
\cmidrule(lr){2-4}\cmidrule(lr){5-7}\cmidrule(lr){8-10}
Benchmark & $1\times$ & $2\times$ & $\Delta$ & $1\times$ & $2\times$ & $\Delta$ & $1\times$ & $2\times$ & $\Delta$ & \multicolumn{1}{r@{}}{\raisebox{-2pt}{\includegraphics[page=9,trim=0 2bp 0 0,clip,width=\gainstripwidth]{fig/adapter_gain_strips.pdf}}} \\
\midrule
JevBench-231 & 83.55 & \textbf{90.48} & \textbf{+6.93} & 85.28 & 85.71 & +0.43 & 85.71 & 86.15 & +0.43 & \gainstrip{1} \\
OpenDecisions & 73.84 & \textbf{76.87} & \textbf{+3.03} & 71.50 & 73.60 & +2.10 & 73.95 & 75.36 & +1.40 & \gainstrip{2} \\
DecisionBench med. & 80.64 & 84.94 & +4.30 & 80.14 & 86.69 & +6.55 & 80.28 & \textbf{87.44} & \textbf{+7.16} & \gainstrip{3} \\
DecisionBench hard & 65.85 & \textbf{68.23} & +2.38 & 56.88 & 65.19 & \textbf{+8.31} & 67.19 & 65.68 & $-$1.51 & \gainstrip{4} \\
S1MB & 37.75 & \textbf{45.53} & \textbf{+7.78} & 40.16 & 45.49 & +5.34 & 39.10 & 45.33 & +6.23 & \gainstrip{5} \\
This-That & 48.13 & \textbf{59.65} & \textbf{+11.52} & 47.78 & 57.31 & +9.53 & 47.31 & 57.95 & +10.64 & \gainstrip{6} \\
Typed Decisions & 64.15 & 66.90 & \textbf{+2.75} & 65.90 & 68.40 & +2.50 & 66.45 & \textbf{68.65} & +2.20 & \gainstrip{7} \\
MMDM & 44.99 & \textbf{49.19} & \textbf{+4.19} & 45.65 & 48.98 & +3.33 & 45.84 & 48.77 & +2.93 & \gainstrip{8} \\
\bottomrule
\end{tabular*}
\caption{One-copy scores ($1\times$, \layout{SQO}), two-copy scores ($2\times$, \layout{SQOSQO}), and their difference ($\Delta$) using the released option order on every question.  Bold marks the highest two-copy score and the largest gain in each row. The first plot shows each two-copy score relative to the best on that benchmark (zero), with the best score printed alongside. The second shows the change from each checkpoint's own one-copy score. Both axes use native score points.}
\label{tab:adapt_gain}
\end{table*}

\subsection{JevPTS-Adaptation: Main Results}
\label{sec:adaptation_results}
\label{sec:transfer}

\paragraph{JevPTS-Adaptation improves model scaling during prefilling.}
We compare JevPTS-Adaptation with two single-copy controls on the same 22,367 records and with the same 699 updates. The equal-exposure control presents each record once, matching the number of supervised decisions. The equal-token control repeats single-copy examples until it matches the mixed adapter's 77.55M input tokens. At test time, JevPTS-Adaptation achieves the highest two-copy score in six of eight evaluations and the largest gain from one to two copies in six of eight (Table~\ref{tab:adapt_gain}). On DecisionBench hard, the token-matched control gains more from rereading (+8.31 points), however JevPTS-Adaptation still achieves the highest two-copy score (68.23).

\begin{figure}
\centering
\includegraphics[width=\linewidth]{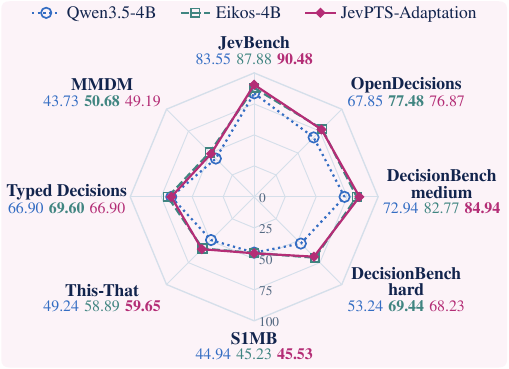}
\caption{Two-copy checkpoint comparison (\layout{SQOSQO}). Each spoke shows native scores on a common 0--100 scale. Values follow legend order, with the highest in bold.}
\label{fig:adapt_fixed}
\end{figure}

\paragraph{Naive loss without extra calibration matches complex-trained Eikos.}
We train on the public release of Eikos’s decision data using only soft cross-entropy on the option probabilities. Eikos also uses auxiliary losses for rationale prediction, cross-lingual consistency, and latent prediction \citep{vicentino2026eikos}. With the same two-copy input (\layout{SQOSQO}), our adapter outperforms Eikos-4B on 4 out of 8 evaluations (Figure~\ref{fig:adapt_fixed}). Remarkably, it exceeds Eikos by 2.60 points on JevBench (90.48 vs. 87.88) and by 2.16 points on DecisionBench medium (84.94 vs. 82.77).

\subsection{JevPTS-Gating: Main Results}

We first compare JevPTS and JevPTS-Gating with other test-time scaling methods on JevBench using Qwen3.5-4B and then validate the clear effectiveness of JevPTS-Gating across eight benchmarks.

\begin{figure}[h]
\centering
\includegraphics[width=\columnwidth]{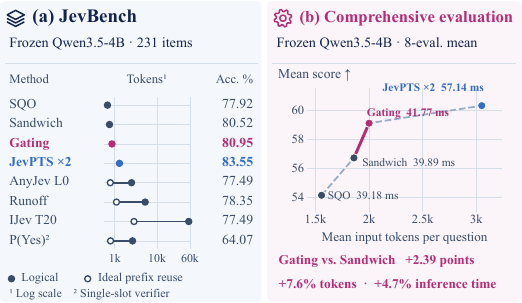}
\caption{Results with the frozen Qwen3.5-4B: (a) accuracy and input cost on JevBench; (b) Pareto frontier of the four evaluated layouts across eight equally weighted evaluations. The highlighted segment shows the move from Sandwich to JevPTS-Gating. Time labels report mean decision latency on the 231 JevBench questions. In (a), open dots mark the minimum new tokens under ideal prefix reuse within that question.}
\label{fig:length_gate_value}
\end{figure}

Figure~\ref{fig:length_gate_value}a shows that on JevBench, JevPTS and the JevPTS-Gating achieve the highest performance improvement (from 77.92 to 83.55) and competitive token efficiency compared with other test-time scaling methods. Figure~\ref{fig:length_gate_value}b further shows that JevPTS-Gating reduces tokens by 34.4\% while losing only 1.21 points; moving from Sandwich to the JevPTS-Gating raises the mean score by 2.39 points for 7.6\% more input tokens and 4.7\% latency.

%% file: section/6_understanding.tex
\begin{figure}[htbp]
\centering
\includegraphics[width=\linewidth]{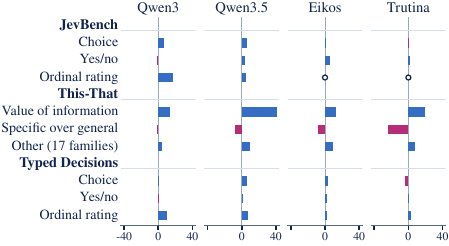}
\caption{Change in top-choice accuracy from each frozen model's native layout to \layout{SQOSQO}, with the options in their original order. Each question contributes once.}
\label{fig:rq1_types}
\end{figure}
\section{Understanding Prefill Scaling}
\label{sec:understanding}
We study three questions about how repeated input changes a decision. \textbf{RQ1.} Which questions benefit most, and how does attention aggregate information across different copies? \textbf{RQ2.} What role do different layers play in prefill-time scaling? \textbf{RQ3.} How do copy count and field order affect scores across benchmarks?

\subsection{RQ1. Which questions benefit most, and how does attention aggregate information across different copies?}
\label{sec:rq_context}

We conducted additional analysis to identify which question types benefit most from prefill time scaling. As shown in Figure~\ref{fig:rq1_types}, across the 19 question-content families in This-That, the frozen Qwen3.5-4B model achieves its largest improvement on This-That’s \emph{Value of information} questions (+41.11 points). For the three System-1 question types represented by JevBench and Typed Decisions, JevPTS exhibits relatively uniform performance gains.

\begin{figure}
\centering
\includegraphics[width=\linewidth]{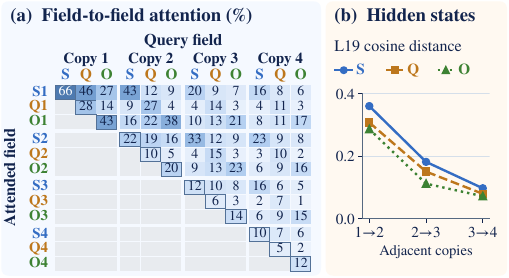}
\caption{JevPTS-Adaptation over all 231 JevBench questions. Columns attend to rows. Shares average the eight full-attention layers and include the unplotted prefix in the denominator. Gray cells are causally masked.}
\label{fig:rq1_fields}
\end{figure}

Following \citet{clark2019attention}, we sum attention by field and compare matched token states using cosine distance \citep{ethayarajh2019contextual}. For each of the nine fields in copies 2--4, an earlier instance of that field receives the largest mean share among preceding fields (Figure~\ref{fig:rq1_fields}). For example, $S_2$ assigns 43.45\% to $S_1$, 8.80\% to $Q_1$ and 16.33\% to $O_1$. Layer-19 changes shrink for all three fields, with successive state-token distances of 0.361, 0.182 and 0.098.

\subsection{RQ2. What role do different layers play in prefill-time scaling?}

\begin{figure}
\centering
\includegraphics[width=\linewidth]{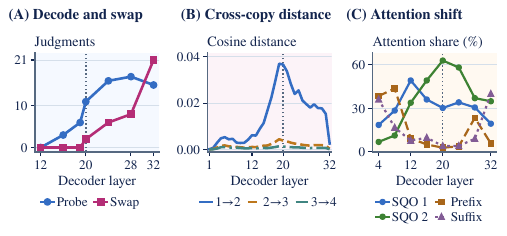}
\caption{Layerwise measurements on JevBench. (A) A probe succeeds if it predicts the one- and two-copy winners on the same question. A swap succeeds if each recipient adopts the other's winner. (B) Mean cosine distance at the last prompt token between adjacent copy counts on all 231 questions. (C) Attention from that token to the prefix, suffix and each copy on the same 231 two-copy inputs. Dotted lines mark layer 20.}
\label{fig:rq_decisions}
\end{figure}

We conduct layerwise analysis to further understand the model's performance. By layer 20 of JevPTS-Adaptation, the readout state already encodes which option each prompt will favor. We examine 21 judgments where one and two copies select different winners, the linear probes trained separately for each layout and tested on held-out source states identify both eventual winners in 11 of these judgments at layer 20 (Figure~\ref{fig:rq_decisions}A). Across all 231 questions, the mean cosine distance between the one- and two-copy readout states peaks at layer 19 (0.0369), stays near its peak at layer 20 (0.0365), and falls to 0.0026 at layer 32. Adding a third or fourth copy produces a smaller change at every layer (Figure~\ref{fig:rq_decisions}B). In two-copy prompts (Figure~\ref{fig:rq_decisions}C), the readout token allocates 74.6\% of its attention to the template prefix and suffix at layer 4, favors the first copy at layer 12 and the second at layers 16--28, and attends most to the suffix (40.0\%) at layer 32 just before next-token scoring. This reveals that, from shallow to deep layers, the model internally exhibits a sequential focus on the format, the first copy, and the second copy.

What happens if we exchange only the last prompt token's state and run the remaining layers on each recipient's own prefix \citep{zhang2024patching}? We refer to the model that supplies hidden states as the provider and the model that consumes them as the receiver. At layer 20, only 2 of the 21 swaps transfers both winners and 33 of the 42 final option probabilities are closer in total variation to the receiver's original distribution. By layer 28, 41 directions end closer to the provider, and 8 swaps transfer both winners, up from 6 at layer 24. These results suggest that later layers can use the receiver's prefix to revise an early transplanted state, consistent with the readout's attention to preceding copies (Appendix Figure~\ref{fig:mechanism}A). In clean two-copy runs, we also project each layer's state through the final output head. The mean total variation from the final option probabilities is 0.390 at layer 20 and ranges from 0.106 to 0.184 across layers 24--31.

\subsection{RQ3. What Do Additional Copies and Different Layouts Affect?}
\label{sec:rq_copies}
\begin{figure}
\centering
\includegraphics[width=\linewidth]{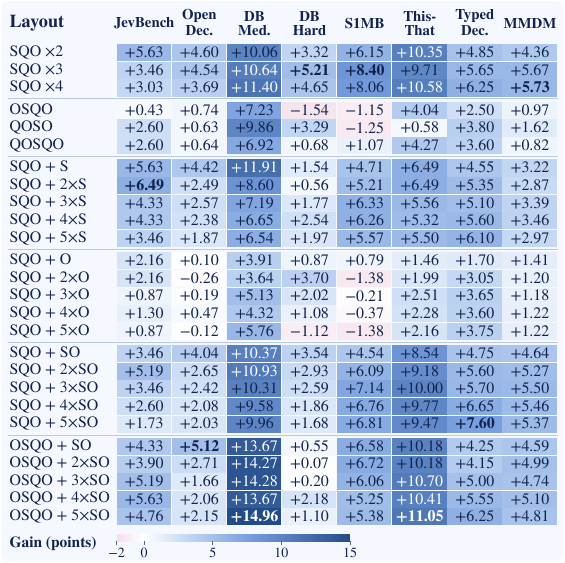}
\caption{Frozen Qwen3.5-4B score change from \layout{SQO} in native points on the released option order. DB denotes DecisionBench. For example, $2\!\times\!SO$ appends two state--option pairs. Bold marks the largest measured gain in each column.}
\label{fig:rq3_layout_gains}
\end{figure}

We vary the copy count on frozen Qwen3.5-4B (Figure~\ref{fig:rq3_layout_gains}). A second complete copy improves over a single \layout{SQO} in all eight evaluation columns, with gains of 3.32 to 10.35 points. A third copy further improves five evaluation columns by 0.58 to 2.25 points including DB hard, DB medium, S1MB, Typed Decisions, and MMDM, demonstrates the scaling potential of prefill-time extension.

To further investigate the effects of different fields, we selectively repeated different fields. The experimental results reveal the value of prefill time scaling as a scaling axis. Appending the state once (\layout{SQOS}) outperforms appending the options once (\layout{SQOO}) in all eight evaluation columns. Specifically, on DB Medium, repeating the state yields a gain of 11.91 points, whereas repeating the options only yields a gain of 3.91, indicating that S repetition has a unique value for prefill time scaling. Moving the extra options from the end (\layout{SQOO}) to the front (\layout{OSQO}) preserves the number of fields while raising the gain from $+3.91$ to $+7.23$ points on DecisionBench medium and changing it from $+0.87$ to $-1.54$ on hard, reflecting that repetition of different fields may have complex effects.

This suggests that, beyond repeating SQO, S, Q, and O inherently support selective repetition, opening up more possibilities for prefill time scaling. Experiments show that, after SQO, continuing to add $k$ S's yields a significantly larger performance improvement than adding $k$ O's (4.42 vs.\ 0.10 with $k=1$ on OpenDecisions), while simultaneously repeating SO yields further performance gains on DB Hard compared with repeating S (3.54 vs.\ 1.54 with $k=1$). Adding one O before SQO+$k$*SO achieves a substantially larger performance gain on DB Medium ($+13.67$ vs.\ $+10.37$ with $k=1$). In particular, on S1MB, DecisionBench and This-That, the best performance often occurs when $k \neq 1$ (e.g., $k_{\mathrm{best}}=5$ with the OSQO+$k$*SO layout on DB Medium). These complex and significant interactions demonstrate the enormous potential of prefill time scaling.

%% file: section/7_conclusion.tex
\section{Conclusion}
Prefill time scaling (PTS) gives a System-1 decision model additional computation before its final choice. Experiments across seven benchmarks show that JevPTS with two complete copies improves on the native layout and outperforms other test-time scaling methods. JevPTS-Adaptation trains the model with mixed prefill budgets and increases the benefit of PTS on most benchmarks under both supervision-matched and token-matched comparisons. The proposed training-free gating method further improves token efficiency substantially. The layer interventions help explain how the extra context can affect the answer: a changed choice can be decoded in a middle layer, and attention from shallow to deep layers shifts from earlier copying to later copying and finally becomes stable enough to support decoding probabilities. 
More broadly, our findings suggest that the potential of prefill computation for building more capable System-1 decision models remains largely unexplored.

\section*{Limitations}
Although prefill time scaling demonstrates consistent benefits across a broad range of benchmarks, its effectiveness varies across checkpoints, tasks, and input layouts. While our proposed method offers advantages over other methods, additional prefill computation requires longer inputs, yielding an accuracy–efficiency trade-off whose specific balance depends on the task.

%% file: section/appendix.tex
\appendix
\section{Implementation Details}
\label{app:data}

\paragraph{Data.}
We use the public releases of \href{https://huggingface.co/datasets/fstandhartinger/jevbench}{JevBench}, \href{https://huggingface.co/datasets/jgeuter/OpenDecisions}{OpenDecisions}, \href{https://huggingface.co/datasets/akhilaaa3/decision-bench}{DecisionBench}, \href{https://huggingface.co/datasets/hotchpotch/S1MB-english-v1}{S1MB-English}, \href{https://huggingface.co/datasets/limberc/this-that-complex-decisions}{This-That}, \href{https://huggingface.co/datasets/LocalLLaMA/typed-decisions}{Typed Decisions} and \href{https://huggingface.co/datasets/shenjunhao/mmdm}{MMDM}. The training records come from \href{https://huggingface.co/datasets/caiovicentino1/eikos-decisions}{the cleaned Eikos release}, revision \texttt{cebb4a2}. The released Eikos checkpoint was trained using a historical data pool. Its score is an external reference. The pure and mixed adapters provide the controlled training comparison.

\paragraph{Rendering and scoring.}
The adapted model follows the Eikos rendering convention. The state, criterion and described lettered options are fields of one user message. We repeat those fields in the chosen order, apply the chat template once with thinking disabled, and restrict the final softmax to the allowed answer letters. Field boundaries and the assistant prefix count toward input length. Other models retain their respective renderers and option mappings. For MMDM, we report accuracy over all 4,745 hard-label items. We do not average raw scores across benchmarks.

\begin{figure*}[t]
\centering
\includegraphics[width=\textwidth]{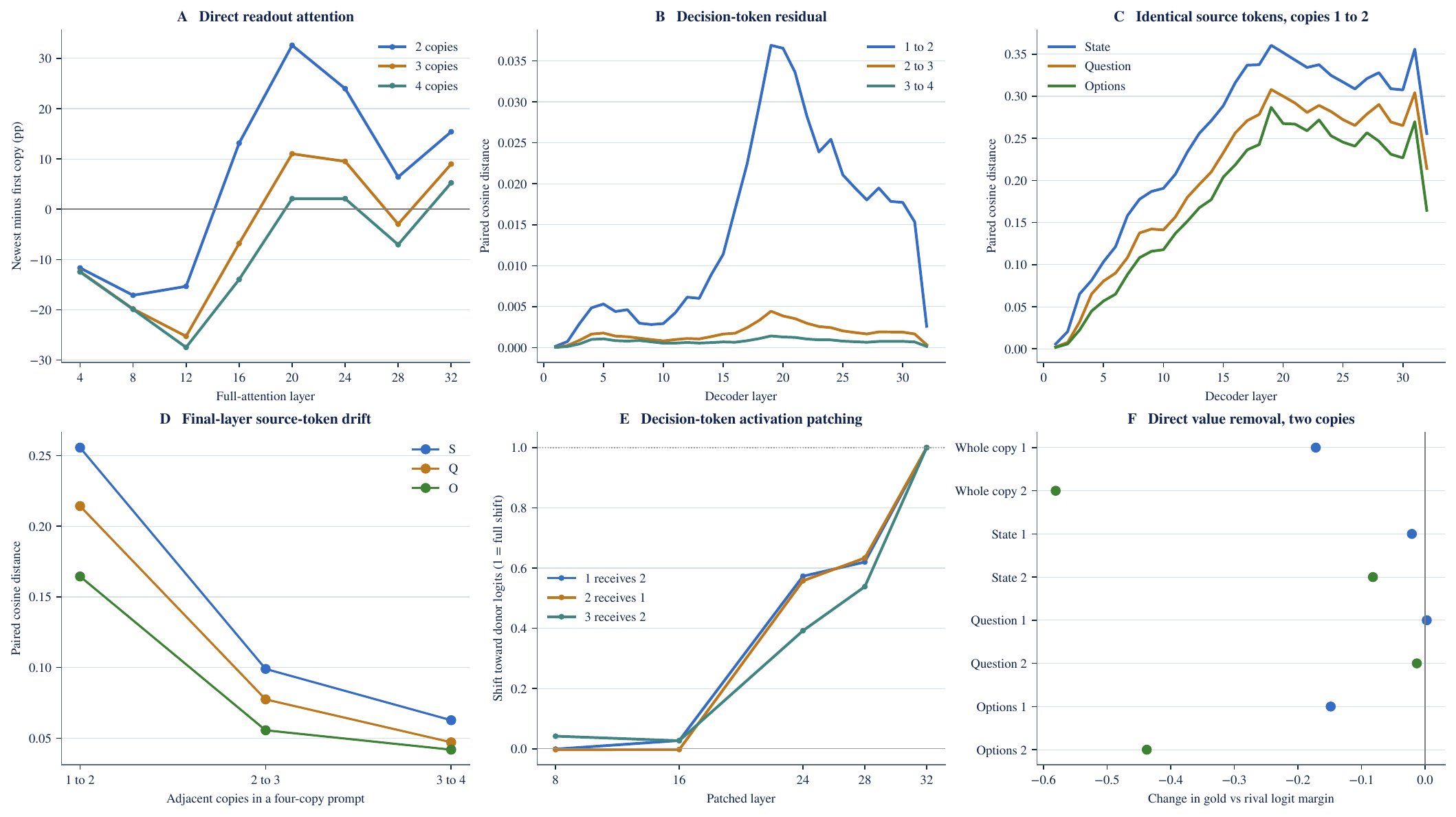}
\caption{Layerwise measurements of the mixed adapter on JevBench in source order. A and B use the final prompt token for all 231 questions. C and D align identical field tokens within the four-copy prompt on the same questions. E exchanges the final-token states between copy budgets on one question from each of 48 prespecified source states. A coefficient of one transfers the full centered donor-logit shift. F removes a field's direct value contribution on the same 48 items. Negative values indicate a loss of gold-option margin.}
\label{fig:mechanism}
\end{figure*}

\paragraph{Representation and intervention measurements.}
We capture the 2,560-dimensional residual at the last assistant-template position after each block, upstream of the final normalization. In the dual ridge probe, we center each feature using its training fold, scale to unit mean squared example norm, fit an unpenalized intercept and use a ridge penalty of 0.001. All examples from a state remain in the same fold. An option-count and length prior predicts the eventual winner in 31.17\% of one-copy judgments and 35.50\% of two-copy judgments. At layer 24 the corresponding trained probes reach 96.97\% and 98.27\%. We assign all questions from the same source state to the same fold, so the probe is evaluated on held-out states.

For each value intervention we reconstruct the contribution of a field from the attention probabilities, values, and native sigmoid gate. We subtract that contribution immediately before the output projection at the decision position in the eight full-attention layers, recomputing downstream activations. The full reconstruction agreed with the original module input to within 0.40\% relative $\ell_2$ error on the sample, and a sham intervention preserved every candidate logit. For the state swap in Figure~\ref{fig:mechanism}E, we center option logits separately within each question. We project the displacement induced by the intervention onto the clean donor--recipient displacement and normalize by its squared size aggregated over questions, averaging across candidates within each question. A final-layer swap recovers the donor exactly under this measurement. Across 48 source states, removing the second menu's attention-weighted values reduces the correct option's lead over its strongest competitor by 0.438 logits on average, compared with 0.148 for the first menu.

\paragraph{Tracking the same field tokens across copies.}
For Figure~\ref{fig:rq1_fields}, we align token IDs across four identical \layout{SQO} copies, omit field boundaries and select up to 24 evenly spaced matched positions per field. For each query token we sum attention to visible tokens in each of the twelve fields. The denominator includes the template prefix. The outlined diagonal includes the query and earlier tokens in its field. We average over heads, selected positions, eight full-attention layers, 231 questions. For the same positions we measure $1-\cos(h_r,h_{r+1})$ after layer 19. Across sampled $S_2$ tokens, $Q_1$ and $O_1$ receive 25.13\% together. In the two-copy prompt, measuring only the closing punctuation token of $S_2$ gives 40.00\%.

\paragraph{Numerical agreement.}
The native accuracies in the activation collection runs were 83.55, 90.48, 90.48 and 89.61\% for one to four copies. The number of winning-letter disagreements with the epoch-end runs was 0, 0, 0 and 1 out of 231. We report the epoch-end scores for behavioral scaling and use matched clean baselines for interventions. On JevBench, the mixed adapter scores 90.48\% at two copies in the epoch-end evaluation (Table~\ref{tab:adapt_gain}) and 90.48\% in the matched checkpoint comparison (Figure~\ref{fig:adapt_fixed}). Batch-dependent BF16 rounding can change near-tied choices. In the 21-choice comparison both clean choices agree across the original, probe and swap runs.

\paragraph{Measure the latency.}
We timed frozen Qwen3.5-4B in BF16 on one NVIDIA RTX PRO 6000 Blackwell GPU using all 231 JevBench questions in their original option order. We tokenized the prompts and selected the gated layouts in advance. For each decision, we measured wall-clock time from CPU-side input tensor construction through transfer to the GPU, a full prefill pass without KV-cache reuse, and selection of the winning option on the CPU. We synchronized CUDA immediately before and after each measurement. After three warm-up passes, we timed three full passes for batch size 1 and for randomly grouped batches of eight, and two full passes for length-sorted batches of eight. Within each grouping, all layouts used the same batches. Figure~\ref{fig:length_gate_value}b reports mean single-question latency at batch size 1.

Table~\ref{tab:jev-batch-grouping} reports amortized time per question (total inference time divided by the number of questions). With random grouping, a long prompt can force seven shorter prompts to be padded to its length. Sorting by single-copy SQO length before forming batches reduced the ratio of padded input positions to actual tokens from $3.76\times$ to $1.09\times$ for SQO. Its time per question fell from 103.81 to 29.32~ms. Length sorting also reduced time for all other layouts, although full repetition (SQOSQO) still took 6.7\% longer per question than at batch size 1.

\begin{table}[htbp]
\centering
\small
\setlength{\tabcolsep}{4pt}
\begin{tabular}{@{}lrrr@{}}
\toprule
 & Batch 1 & \multicolumn{2}{c}{Batch 8} \\
\cmidrule(l){3-4}
Layout & Single & Random & Length-sorted \\
\midrule
SQO & 39.18 & 103.81 & 29.32 \\
Sandwich (QOSQO) & 39.89 & 109.24 & 32.58 \\
SQOSQO & 57.14 & 224.13 & 60.96 \\
JevPTS-Gating & 41.77 & 112.58 & 37.10 \\
\bottomrule
\end{tabular}
\caption{Mean milliseconds per JevBench question on one RTX PRO 6000. Batch-8 columns measure offline throughput in milliseconds per question.}
\label{tab:jev-batch-grouping}
\end{table}

\section{Supplementary Experiments}

\subsection{Scaling JevPTS-Adaptation to more copies}

Table~\ref{tab:transfer} shows the results of scaling JevPTS-Adaptation to three copies. From two to three copies, JevPTS-Adaptation improves on 3 of the 8 benchmarks and further increases its score on DB Medium to 85.52\%.

\begin{table}[h]
\centering\small
\begin{tabular}{@{}lrrrr@{}}
\toprule
Benchmark & Items & One & Two & Three\\
\midrule
JevBench & 231 & 83.55 & 90.48 & 90.48 \\
OpenDecisions & 2,352 & 73.84 & 76.87 & 76.79 \\
DB Medium & 293 & 80.64 & 84.94 & 85.52 \\
DB Hard & 293 & 65.85 & 68.23 & 68.18 \\
S1MB & 2,690 & 37.75 & 45.53 & 46.33 \\
This-That & 1,710 & 48.13 & 59.65 & 59.47 \\
Typed Decisions & 2,000 & 64.15 & 66.90 & 66.50 \\
MMDM & 4,745 & 44.99 & 49.19 & 49.46 \\
\bottomrule
\end{tabular}
\caption{The same mixed-copy adapter at three inference budgets. Items counts the scored questions. Each DecisionBench split averages over 80 states containing 293 questions. The MMDM count covers its hard-label targets.}
\label{tab:transfer}
\end{table}

\subsection{Corrections across copies for the mixed adapter}

\begin{figure}[h]
\centering
\includegraphics[width=\linewidth]{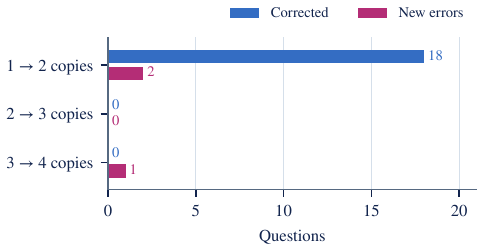}
\caption{Changes in correctness on JevBench as the same mixed adapter reads one through four copies. Each question uses its released menu at every budget.}
\label{fig:rq_copy_count}
\end{figure}

In the epoch-end JevBench evaluation, the mixed-copy adapter scores 83.55\%, 90.48\%, 90.48\%, and 90.04\% with one to four copies, respectively. The second copy corrects 18 judgments and introduces 2 errors (Figure~\ref{fig:rq_copy_count}). The third and fourth copies correct none. The fourth introduces 1 new error. Of the 22 judgments still wrong with two copies, none becomes correct at either of the larger budgets.

\subsection{Rereading Gains by Question Type}
\label{app:question_types}
Table~\ref{tab:question_type_gains} groups JevBench and Typed Decisions by their published answer formats. This-That assigns each question to one of 19 official decision families \citep{cheng2026thisthat}. We label \texttt{value\_of\_information} as \emph{Value of information} and \texttt{lex\_specialis} as \emph{Specific over general}. We pool the other 17 families as \emph{Other} before calculating accuracy. We pair the two layouts on each question in its original option order, preserving the benchmark's treatment of ties. JevBench's 18 ordinal questions keep their natural order.

\begin{table}[t]\centering\footnotesize
\setlength{\tabcolsep}{1.5pt}
\begin{tabular}{lrrrrr}\toprule
Format or family & Items & Q3 & Q3.5 & Eikos & Trutina \\
\midrule
\multicolumn{6}{l}{\emph{JevBench}}\\
Choice & 139 & +7.19 & +6.47 & +0.72 & -0.72 \\
Yes/no & 74 & -1.35 & +4.05 & +5.41 & +1.35 \\
Ordinal rating & 18 & +16.67 & +5.56 & 0.00 & 0.00 \\
\multicolumn{6}{l}{\emph{This-That}}\\
Value of information & 90 & +13.33 & +41.11 & +13.33 & +18.89 \\
Specific over general & 90 & -1.11 & -7.78 & -7.78 & -23.33 \\
Other (17 families) & 1530 & +4.44 & +9.61 & +9.22 & +7.71 \\
\multicolumn{6}{l}{\emph{Typed Decisions}}\\
Choice & 600 & +0.50 & +6.50 & +3.83 & -3.50 \\
Yes/no & 600 & -0.17 & +0.17 & +2.67 & +1.17 \\
Ordinal rating & 800 & +10.00 & +7.12 & +2.75 & +2.62 \\
\bottomrule\end{tabular}
\caption{Percentage-point change in top-choice accuracy from each native layout to \layout{SQOSQO}. Q3 and Q3.5 denote the Qwen 4B checkpoints.}
\label{tab:question_type_gains}\end{table}

The two highlighted This-That families each contain 90 questions. On \emph{Value of information}, which asks what additional information would settle a decision, frozen Qwen3.5-4B answers 42 questions correctly with one copy and 79 with two (+41.11 points). On \emph{Specific over general}, it goes from 47 correct to 40 ($-7.78$ points). All four checkpoints gain on the former family and lose on the latter. Across the other 17 families, Qwen3.5-4B gains a net 147 correct answers on 1,530 questions (+9.61 points).

\begin{figure}[ht]
\centering
\includegraphics[width=\linewidth]{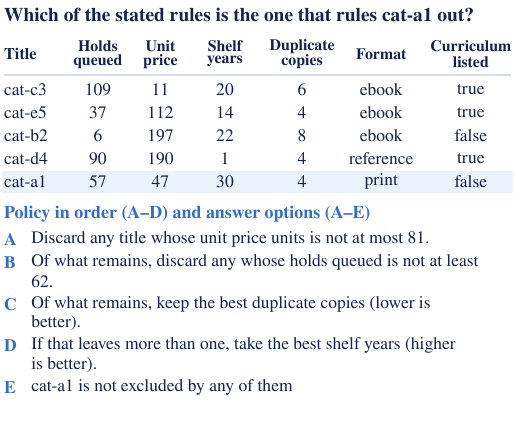}\par\smallskip
\includegraphics[width=\linewidth]{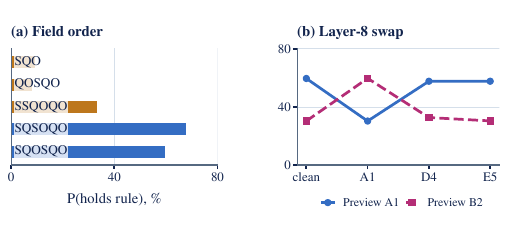}
\caption{Frozen Qwen3.5-4B on the A1 exclusion item in its published option order. The top panel gives the full item, with the five title records tabulated and the four policy rules listed as options A--D. (a) Gold-rule probability by layout. The final three layouts contain the same tokens. (b) Probability of the holds rule with A1 or B2 as the first question's target. All tests end by asking about A1.}
\label{fig:rq1_a1}
\end{figure}

\paragraph{Which rule eliminates A1?}
In the This-That item shown in Figure~\ref{fig:rq1_a1}, library title A1 meets the price ceiling (47 versus 81) but has only 57 reservations, below the minimum of 62. Asked which rule excludes A1, frozen Qwen3.5-4B selects the price rule with \layout{SQO} and \emph{not excluded} with \layout{QOSQO}. Figure~\ref{fig:rq1_a1}a compares three layouts with the same 975 tokens in different orders. With both states before the question (\layout{SSQOQO}), the price and reservation rules tie at 33.30\%, and the readout selects price. With the question between the two states, both \layout{SQSOQO} and \layout{SQOSQO} select the reservation rule (67.86\% and 59.60\%, respectively). Increasing A1's reservations to 67 makes it eligible. The two-copy prediction changes to \emph{not excluded}, while the single-copy prediction stays on price.

To test what the second state carries, we change the first question's target and matching menu entry from A1 to B2, keeping both states and the final question about A1 fixed. This reduces the probability of the reservation rule from 59.60\% to 30.32\%. We then exchange the layer-8 hidden states at the 53 positions covering A1's second record between the two runs and resume the forward pass \citep{zhang2024patching}. In the A1-preview run the probability falls to 30.29\% and the model switches to price; in the B2-preview run it rises to 59.69\% and the model switches to reservations (Figure~\ref{fig:rq1_a1}b). Swapping equal-length windows over D4 or E5 preserves both original choices.

\paragraph{A five-way choice corrected only by complete repetition.}
A second item from the same family (\texttt{but\_for\_cause-0079}) asks which rule excludes flight corridor \texttt{cor-n}. The corridor passes the population limit (42, maximum 52) but exceeds the wind limit (33 knots, maximum 12). We screened for cases where \layout{SQO} and \layout{QOSQO} failed and \layout{SQOSQO} succeeded, then tested the two additional field orders from Figure~\ref{fig:rq1_a1}a. On this item, \layout{SQO}, \layout{QOSQO}, \layout{SSQOQO} and \layout{SQSOQO} all select the population rule. Only \layout{SQOSQO} selects the wind rule. The three layouts containing two of each field use the same 725 tokens; in their displayed order (\layout{SSQOQO}, \layout{SQSOQO}, \layout{SQOSQO}), the wind rule receives 20.61\%, 39.29\% and 40.35\% of the five-way probability mass.

\subsection{Does input length alone explain the second-copy gain?}
\label{app:matched-second-copy}

On all 231 JevBench questions in their published option order, we keep the first \layout{SQO} and final answer cue fixed. We replace the second copy with repeated space tokens, tokens sampled uniformly from the ordinary vocabulary, or a permutation of the original token IDs. A fourth control permutes the three field spans as units, preserving token order within each field. We operate on token IDs and retain boundary-spanning tokens, so every replacement has exactly the same input length and readout position as the intact two-copy prompt for that question. Space tokens remain visible to the model.

\begin{table}[ht]
\centering
\small
\begin{tabular}{@{}lrr@{}}
\toprule
Second block after \layout{SQO} & Frozen & Adapted \\
\midrule
None (single copy) & 77.92 & 83.12 \\
\midrule
Space tokens & 80.52 & 83.55 \\
Random vocabulary tokens & 79.08 & 83.55 \\
Second-copy tokens shuffled & 78.35 & 83.55 \\
Second-copy fields reordered & 82.83 & 90.19 \\
Intact \layout{SQO} & 83.12 & 90.48 \\
\bottomrule
\end{tabular}
\caption{JevBench top-1 accuracy (\%) for frozen Qwen3.5-4B and JevPTS-Adaptation. Each randomized condition averages scores over three fixed seeds for the replacement, with a single final readout per input.}
\label{tab:matched-second-copy}
\end{table}

Table~\ref{tab:matched-second-copy} shows that adding spaces recovers part of the frozen model's gain but only 0.43 points for the adapted model. At the same length, the intact copy beats token shuffling by 4.76 and 6.93 points, respectively. Reordering whole fields costs just 0.29 points on each model. Preserving the sequence within fields thus retains most of the benefit, even when the fields appear in a different order. We use the paired rerun throughout: frozen two-copy and adapted single-copy accuracy each differ from the main evaluation by one fewer correct answer.
\section{Detailed Results}
\subsection{Detailed Results of other Test-time Scaling methods}
\label{app:readout-comparison}

We evaluate where to spend additional inference compute on the same frozen Qwen3.5-4B. Table~\ref{tab:readout-comparison} reports top-1 accuracy on all 231 public JevBench questions. We also report the 139 questions of type \emph{Choice} separately because IJev studied this subset.  The 74 yes/no and 18 ordinal questions extend Runoff and IJev to two additional decision types.

\begin{table*}[t]
\centering
\footnotesize
\setlength{\tabcolsep}{3pt}
\begin{tabular}{@{}lrrrrrr@{}}
\toprule
Method & All (231) & Choice (139) & Yes/no (74) & Ordinal (18) & Readouts & Input tokens \\
\midrule
Single copy (\layout{SQO}) & 77.92 & 79.86 & 75.68 & 72.22 & 1.00 & 669 \\
AnyJev L0 (native) & 77.49 & 78.42 & 78.38 & 66.67 & 3.44 & 2,486 \\
Runoff & 78.35 & 79.86 & 75.68 & 77.78 & 7.16 & 5,209 \\
IJev ($T=1$) & 67.97 & 66.19 & 71.62 & 66.67 & 7.35 & 5,255 \\
IJev ($T=2$) & 77.49 & 79.86 & 72.97 & 77.78 & 11.03 & 7,924 \\
IJev ($T=20$) & 77.49 & 79.86 & 72.97 & 77.78 & 77.18 & 55,954 \\
$P(\mathrm{Yes})$ (released verifier) & 64.07 & 63.31 & 62.16 & 77.78 & 3.68 & 2,616 \\
$P(\mathrm{Yes})$ (chat verifier) & 71.00 & 76.26 & 59.46 & 77.78 & 3.68 & 2,780 \\
JevPTS (\layout{SQOSQO}) & 83.55 & 86.33 & 79.73 & 77.78 & 1.00 & 1,284 \\
\bottomrule
\end{tabular}
\caption{Top-1 accuracy (\%) and mean logical cost per question.}
\label{tab:readout-comparison}
\end{table*}

\paragraph{Readout protocols.}
AnyJev L0 averages its typed readout over cyclic option orders using the released batch-prior strength of 0.75 \citep{zhang2026anyjev}. Runoff scores candidates individually, retains those covering 99\% of the pointwise probability mass (at least three when available), and averages listwise predictions over cyclic orders of the finalists \citep{huang2026consider}. IJev uses the pointwise scores to initialize the option order, updates it after each prior-corrected cyclic average, and combines predictions across $T$ rounds \citep{zhang2026ijev}. For $P(\mathrm{Yes})$, we score every candidate for the single answer slot and select the one with the highest verification probability, using either the released verifier or the chat prompt \citep{stambler2026pyes}.

\paragraph{Accuracy and readout cost.}
On the 231 JevBench questions, JevPTS answers 193 correctly (83.55\%), 12 more than Runoff (181/231), the strongest multi-readout baseline in Table~\ref{tab:readout-comparison}. JevPTS leads on Choice (86.33\%) and Yes/no (79.73\%) and ties the best ordinal score (14/18, 77.78\%). It uses one readout and 1,284 input tokens per question on average. The multi-readout baselines in the table use 3.44--77.18 readouts and 2,486--55,954 input tokens. The single-copy control also uses one readout, averaging 669 input tokens and scoring 77.92\%.

\subsubsection{Detailed Results of JevPTS-Gating}
Tables~\ref{tab:gate-q35}--\ref{tab:gate-adapt} compare the length gate with three fixed layouts in the original option order. Each mean gives equal weight to the eight evaluations, with DecisionBench Medium and Hard counted separately.

\begin{table*}[t]
\centering\small
\begin{tabular}{@{}lrrrrrrrr@{}}
\toprule
 & \multicolumn{2}{c}{SQO} & \multicolumn{2}{c}{Sandwich (QOSQO)} & \multicolumn{2}{c}{SQOSQO} & \multicolumn{2}{c}{JevPTS-Gating} \\
\cmidrule(lr){2-3}\cmidrule(lr){4-5}\cmidrule(lr){6-7}\cmidrule(l){8-9}
Evaluation & Score & Tokens & Score & Tokens & Score & Tokens & Score & Tokens \\
\midrule
JevBench & 77.92 & 669 & 80.52 & 747 & 83.55 & 1,284 & 80.95 & 853 \\
OpenDecisions & 63.25 & 392 & 63.89 & 480 & 67.85 & 729 & 68.27 & 702 \\
DecisionBench Medium & 62.87 & 3,183 & 69.79 & 3,537 & 72.94 & 6,300 & 69.79 & 3,537 \\
DecisionBench Hard & 49.92 & 2,825 & 50.60 & 3,045 & 53.24 & 5,586 & 51.12 & 3,066 \\
S1MB & 38.79 & 633 & 39.86 & 826 & 44.94 & 1,205 & 44.61 & 975 \\
This-That & 38.89 & 434 & 43.16 & 509 & 49.24 & 814 & 49.24 & 814 \\
Typed Decisions & 62.05 & 353 & 65.65 & 415 & 66.90 & 651 & 66.90 & 651 \\
MMDM & 39.37 & 3,961 & 40.19 & 5,306 & 43.73 & 7,828 & 41.85 & 5,398 \\
\midrule
Mean & 54.13 & 1,556 & 56.71 & 1,858 & 60.30 & 3,050 & 59.09 & 1,999 \\
\bottomrule
\end{tabular}
\caption{Qwen3.5-4B benchmark scores and mean input tokens per question under each layout.}
\label{tab:gate-q35}
\end{table*}

\begin{table*}[t]
\centering\small
\begin{tabular}{@{}lrrrrrrrr@{}}
\toprule
 & \multicolumn{2}{c}{SQO} & \multicolumn{2}{c}{Sandwich (QOSQO)} & \multicolumn{2}{c}{SQOSQO} & \multicolumn{2}{c}{JevPTS-Gating} \\
\cmidrule(lr){2-3}\cmidrule(lr){4-5}\cmidrule(lr){6-7}\cmidrule(l){8-9}
Evaluation & Score & Tokens & Score & Tokens & Score & Tokens & Score & Tokens \\
\midrule
JevBench & 65.37 & 656 & 71.86 & 729 & 70.56 & 1,257 & 70.56 & 837 \\
OpenDecisions & 31.95 & 401 & 30.79 & 491 & 34.97 & 748 & 34.73 & 711 \\
DecisionBench Medium & 55.58 & 3,190 & 58.86 & 3,536 & 59.35 & 6,315 & 58.86 & 3,536 \\
DecisionBench Hard & 42.40 & 2,837 & 41.83 & 3,049 & 41.00 & 5,609 & 42.77 & 3,072 \\
S1MB & 23.98 & 627 & 29.30 & 815 & 33.13 & 1,193 & 32.51 & 963 \\
This-That & 35.26 & 427 & 35.09 & 500 & 39.88 & 800 & 39.88 & 800 \\
Typed Decisions & 50.45 & 346 & 50.80 & 403 & 54.55 & 637 & 54.55 & 637 \\
MMDM & 35.41 & 3,387 & 34.77 & 4,683 & 36.67 & 5,808 & 35.36 & 4,776 \\
\midrule
Mean & 42.55 & 1,484 & 44.16 & 1,776 & 46.26 & 2,796 & 46.15 & 1,916 \\
\bottomrule
\end{tabular}
\caption{Qwen3-4B benchmark scores and mean input tokens per question under each layout.}
\label{tab:gate-q3}
\end{table*}

\begin{table*}[t]
\centering\small
\begin{tabular}{@{}lrrrrrrrr@{}}
\toprule
 & \multicolumn{2}{c}{SQO} & \multicolumn{2}{c}{Sandwich (QOSQO)} & \multicolumn{2}{c}{SQOSQO} & \multicolumn{2}{c}{JevPTS-Gating} \\
\cmidrule(lr){2-3}\cmidrule(lr){4-5}\cmidrule(lr){6-7}\cmidrule(l){8-9}
Evaluation & Score & Tokens & Score & Tokens & Score & Tokens & Score & Tokens \\
\midrule
JevBench & 83.55 & 702 & 88.74 & 813 & 90.48 & 1,358 & 89.61 & 914 \\
OpenDecisions & 73.84 & 423 & 74.85 & 547 & 76.87 & 801 & 76.95 & 768 \\
DecisionBench Medium & 80.64 & 3,320 & 87.04 & 3,754 & 84.94 & 6,585 & 87.04 & 3,754 \\
DecisionBench Hard & 65.85 & 2,963 & 63.12 & 3,262 & 68.23 & 5,871 & 64.16 & 3,281 \\
S1MB & 37.75 & 697 & 41.93 & 954 & 45.53 & 1,343 & 45.19 & 1,104 \\
This-That & 48.13 & 485 & 50.58 & 613 & 59.65 & 924 & 59.65 & 924 \\
Typed Decisions & 64.15 & 389 & 66.85 & 487 & 66.90 & 732 & 66.90 & 732 \\
MMDM & 44.99 & 4,223 & 47.82 & 5,770 & 49.19 & 8,369 & 48.96 & 5,858 \\
\midrule
Mean & 62.36 & 1,650 & 65.12 & 2,025 & 67.72 & 3,248 & 67.31 & 2,167 \\
\bottomrule
\end{tabular}
\caption{JevPTS-Adaptation benchmark scores and mean input tokens per question under each layout.}
\label{tab:gate-adapt}
\end{table*}

\section{Bootstrap Intervals for Benchmark Scores}
\label{app:order-bootstrap}
\subsection{JevBench}
We resample the 231 JevBench questions with replacement 100,000 times, using the same sampled questions for both methods in each paired comparison. We report the 2.5th and 97.5th percentiles of 100,000 bootstrap means. Tables~\ref{tab:order-frozen} and~\ref{tab:order-adapters} report accuracy and paired gains for frozen models and trained checkpoints, respectively. Table~\ref{tab:source-contrasts} reports paired significance tests, and Table~\ref{tab:order-readouts} compares readout methods. Table~\ref{tab:order-types} breaks down gains by answer type, Tables~\ref{tab:order-selective} and~\ref{tab:order-other-layouts} compare prompt layouts, and Table~\ref{tab:order-scaling} tracks accuracy across copy counts.

\begin{table*}[t]
\centering
\scriptsize
\setlength{\tabcolsep}{3pt}
\begin{tabular}{@{}lccccc@{}}
\toprule
Checkpoint & SQO & QOSQO & SQOSQO & SQOS & Gain vs. native \\
\midrule
Qwen3.5-4B & \(77.92\;[72.29, 83.12]\) & \(80.52\;[75.32, 85.28]\) & \(83.55\;[78.79, 88.31]\) & \(83.55\;[78.79, 88.31]\) & \(+5.63\;[+1.73, +9.52]\) \\
Qwen3-4B & \(65.37\;[59.31, 71.43]\) & \(71.86\;[65.80, 77.49]\) & \(70.56\;[64.50, 76.19]\) & \(69.70\;[63.64, 75.32]\) & \(+5.19\;[+0.87, +9.52]\) \\
Eikos-4B & \(85.71\;[80.95, 90.04]\) & \(88.31\;[83.98, 92.21]\) & \(87.88\;[83.55, 91.77]\) & \(87.45\;[83.12, 91.34]\) & \(+2.16\;[-0.87, +5.19]\) \\
Trutina-4B & \(85.28\;[80.52, 89.61]\) & \(87.45\;[83.12, 91.34]\) & \(87.45\;[83.12, 91.34]\) & \(86.58\;[82.25, 90.91]\) & \(+0.00\;[-3.46, +3.46]\) \\
JevPTS-Adaptation & \(83.55\;[78.79, 88.31]\) & \(88.74\;[84.42, 92.64]\) & \(90.48\;[86.58, 93.94]\) & \(88.74\;[84.42, 92.64]\) & \(+6.93\;[+3.46, +10.82]\) \\
\bottomrule
\end{tabular}
\caption{Accuracy (\%) and paired gain (percentage points). The native reference is QOSQO for Trutina and SQO for the remaining checkpoints.}
\label{tab:order-frozen}
\end{table*}

\begin{table*}[t]
\centering
\footnotesize
\setlength{\tabcolsep}{3pt}
\begin{tabular}{@{}lccc@{}}
\toprule
Training & One copy & Two copies & Gain (pp) \\
\midrule
JevPTS-Adaptation & \(83.55\;[78.79, 88.31]\) & \(90.48\;[86.58, 93.94]\) & \(+6.93\;[+3.46, +10.82]\) \\
SQO, equal tokens & \(85.28\;[80.52, 89.61]\) & \(85.71\;[80.95, 90.04]\) & \(+0.43\;[-2.60, +3.46]\) \\
SQO, equal exposures & \(85.71\;[80.95, 90.04]\) & \(86.15\;[81.39, 90.48]\) & \(+0.43\;[-3.46, +4.33]\) \\
Mixed, one or two copies & \(84.85\;[80.09, 89.18]\) & \(88.31\;[83.98, 92.21]\) & \(+3.46\;[-0.43, +7.36]\) \\
\bottomrule
\end{tabular}
\caption{JevBench accuracy and paired gain for the saved training checkpoints.}
\label{tab:order-adapters}
\end{table*}

\begin{table*}[t]
\centering
\footnotesize
\setlength{\tabcolsep}{3pt}
\begin{tabular}{@{}lcrr@{}}
\toprule
Comparison & $\Delta$ and 95\% interval (pp) & Exact $p$ & Holm $p$ \\
\midrule
Two-copy score, mixed minus equal tokens & \(+4.76\;[+1.73, +8.23]\) & 0.0074 & 0.0295 \\
Two-copy score, mixed minus equal exposures & \(+4.33\;[+1.30, +7.79]\) & 0.0213 & 0.0425 \\
Second-copy gain, Qwen3.5-4B & \(+5.63\;[+1.73, +9.52]\) & 0.0106 & 0.0319 \\
Second-copy gain, Qwen3-4B & \(+5.19\;[+0.87, +9.52]\) & 0.0290 & 0.0425 \\
Second-copy gain, mixed adapter & \(+6.93\;[+3.46, +10.82]\) & 0.0004 & 0.0028 \\
Extra gain, mixed minus equal tokens & \(+6.49\;[+2.60, +10.82]\) & 0.0023 & 0.0135 \\
Extra gain, mixed minus equal exposures & \(+6.49\;[+2.60, +10.39]\) & 0.0023 & 0.0135 \\
\bottomrule
\end{tabular}
\caption{Paired JevBench contrasts. Two-sided exact sign-flip tests exchange the paired outcomes or gains within each question. Holm adjustment covers these seven comparisons.}
\label{tab:source-contrasts}
\end{table*}

\begin{table*}[t]
\centering
\scriptsize
\setlength{\tabcolsep}{3pt}
\begin{tabular}{@{}lcccc@{}}
\toprule
Method & All & Choice & Yes/no & Ordinal \\
\midrule
Single copy (\layout{SQO}) & \(77.92\;[72.29, 83.12]\) & \(79.86\;[73.38, 86.33]\) & \(75.68\;[66.22, 85.14]\) & \(72.22\;[50.00, 88.89]\) \\
AnyJev L0 (native) & \(77.49\;[71.86, 82.68]\) & \(78.42\;[71.22, 84.89]\) & \(78.38\;[68.92, 87.84]\) & \(66.67\;[44.44, 88.89]\) \\
Runoff & \(78.35\;[72.73, 83.55]\) & \(79.86\;[73.38, 86.33]\) & \(75.68\;[66.22, 85.14]\) & \(77.78\;[55.56, 94.44]\) \\
IJev ($T=1$) & \(67.97\;[61.90, 74.03]\) & \(66.19\;[58.27, 74.10]\) & \(71.62\;[60.81, 81.08]\) & \(66.67\;[44.44, 88.89]\) \\
IJev ($T=2$) & \(77.49\;[71.86, 82.68]\) & \(79.86\;[73.38, 86.33]\) & \(72.97\;[62.16, 82.43]\) & \(77.78\;[55.56, 94.44]\) \\
IJev ($T=20$) & \(77.49\;[71.86, 82.68]\) & \(79.86\;[73.38, 86.33]\) & \(72.97\;[62.16, 82.43]\) & \(77.78\;[55.56, 94.44]\) \\
$P(\mathrm{Yes})$ (released verifier) & \(64.07\;[58.01, 70.13]\) & \(63.31\;[55.40, 71.22]\) & \(62.16\;[51.35, 72.97]\) & \(77.78\;[55.56, 94.44]\) \\
$P(\mathrm{Yes})$ (chat verifier) & \(71.00\;[64.94, 76.62]\) & \(76.26\;[69.06, 83.45]\) & \(59.46\;[48.65, 70.27]\) & \(77.78\;[55.56, 94.44]\) \\
JevPTS (\layout{SQOSQO}) & \(83.55\;[78.79, 88.31]\) & \(86.33\;[80.58, 92.09]\) & \(79.73\;[70.27, 87.84]\) & \(77.78\;[55.56, 94.44]\) \\
\bottomrule
\end{tabular}
\caption{Question-level accuracy intervals for the readout comparison on the full panel and within each answer type.}
\label{tab:order-readouts}
\end{table*}

\begin{table*}[t]
\centering
\scriptsize
\setlength{\tabcolsep}{3pt}
\begin{tabular}{@{}lcccc@{}}
\toprule
Type & Qwen3.5-4B & Qwen3-4B & Eikos-4B & Trutina-4B \\
\midrule
Choice & \(+6.47\;[+1.44, +11.51]\) & \(+7.19\;[+1.44, +12.95]\) & \(+0.72\;[-2.88, +4.32]\) & \(-0.72\;[-5.76, +3.60]\) \\
Yes/no & \(+4.05\;[-4.05, +12.16]\) & \(-1.35\;[-6.76, +4.05]\) & \(+5.41\;[+0.00, +12.16]\) & \(+1.35\;[-4.05, +6.76]\) \\
Ordinal & \(+5.56\;[+0.00, +16.67]\) & \(+16.67\;[+0.00, +33.33]\) & \(+0.00\;[+0.00, +0.00]\) & \(+0.00\;[+0.00, +0.00]\) \\
\bottomrule
\end{tabular}
\caption{Two-copy gain over each frozen checkpoint's native layout, by answer type (percentage points).}
\label{tab:order-types}
\end{table*}

\begin{table*}[t]
\centering
\footnotesize
\setlength{\tabcolsep}{3pt}
\begin{tabular}{@{}ccccc@{}}
\toprule
$k$ & SQO $+k$S & SQO $+k$O & SQO $+k$(SO) & OSQO $+k$(SO) \\
\midrule
1 & \(+5.63\;[+1.73, +9.52]\) & \(+2.16\;[-0.43, +5.19]\) & \(+3.46\;[-0.43, +7.36]\) & \(+4.33\;[+0.00, +8.66]\) \\
2 & \(+6.49\;[+2.60, +10.39]\) & \(+2.16\;[-0.43, +5.19]\) & \(+5.19\;[+0.43, +9.96]\) & \(+3.90\;[-0.87, +8.66]\) \\
3 & \(+4.33\;[+0.43, +8.23]\) & \(+0.87\;[-2.16, +3.90]\) & \(+3.46\;[-0.87, +7.79]\) & \(+5.19\;[+0.43, +9.96]\) \\
4 & \(+4.33\;[+0.43, +8.66]\) & \(+1.30\;[-1.73, +4.33]\) & \(+2.60\;[-1.30, +6.93]\) & \(+5.63\;[+1.30, +9.96]\) \\
5 & \(+3.46\;[-0.87, +7.79]\) & \(+0.87\;[-2.16, +3.90]\) & \(+1.73\;[-2.60, +6.06]\) & \(+4.76\;[+0.00, +9.52]\) \\
\bottomrule
\end{tabular}
\caption{Paired gain over single-copy SQO for selective repetition on Qwen3.5-4B (percentage points).}
\label{tab:order-selective}
\end{table*}

\begin{table*}[t]
\centering
\footnotesize
\setlength{\tabcolsep}{3pt}
\begin{tabular}{@{}lclc@{}}
\toprule
Layout & Gain (pp) & Layout & Gain (pp) \\
\midrule
\layout{OSQO} & \(+0.43\;[-4.33, +5.19]\) & \layout{SQOSQO} & \(+5.63\;[+1.73, +9.52]\) \\
\layout{QOSO} & \(+2.60\;[-1.73, +6.93]\) & \layout{SQOSQOSQO} & \(+3.46\;[-1.30, +8.23]\) \\
\layout{QOSQO} & \(+2.60\;[-1.30, +6.49]\) & \layout{SQOSQOSQOSQO} & \(+3.03\;[-1.73, +7.79]\) \\
\bottomrule
\end{tabular}
\caption{Remaining Qwen3.5-4B layout comparisons relative to SQO.}
\label{tab:order-other-layouts}
\end{table*}

\begin{table*}[t]
\centering
\footnotesize
\setlength{\tabcolsep}{3pt}
\begin{tabular}{@{}lcccc@{}}
\toprule
Checkpoint & One copy & Two copies & Three copies & Four copies \\
\midrule
Qwen3.5-4B & \(77.92\;[72.29, 83.12]\) & \(83.55\;[78.79, 88.31]\) & \(81.39\;[76.19, 86.15]\) & \(80.95\;[75.76, 85.71]\) \\
JevPTS-Adaptation & \(83.55\;[78.79, 88.31]\) & \(90.48\;[86.58, 93.94]\) & \(90.48\;[86.58, 93.94]\) & \(90.04\;[86.15, 93.51]\) \\
SQO, equal tokens & \(85.28\;[80.52, 89.61]\) & \(85.71\;[80.95, 90.04]\) & \(85.71\;[80.95, 90.04]\) & \(86.15\;[81.39, 90.48]\) \\
\bottomrule
\end{tabular}
\caption{JevBench accuracy (\%) at four inference budgets.}
\label{tab:order-scaling}
\end{table*}

\subsection{Other main-table benchmarks}
\label{app:transfer-bootstrap}
Tables~\ref{tab:order-transfer-a} and~\ref{tab:order-transfer-b} report 95\% percentile intervals from 100,000 bootstrap resamples for other main-table benchmarks. 
For each paired gain, we evaluate both layouts of the same checkpoint on the same resampled units and subtract the reference-layout score from the two-copy score.

For DecisionBench, we resample the 80 states within each difficulty and retain all questions in each sampled state, following DecisionBench’s official definition of state-macro accuracy: accuracy is first computed within each state and then averaged equally across states. OpenDecisions resamples questions and recomputes Capability, including calibration. S1MB resamples questions within each source dataset and task, recomputes the reference baselines and eligibility, and averages the three task scores. This-That and Typed Decisions resample questions. MMDM resamples the 4,745 hard targets, counting unsupported decisions as errors.

\begin{table*}[t]
\centering\scriptsize
\setlength{\tabcolsep}{3pt}
\resizebox{\ifdim\width>\textwidth\textwidth\else\width\fi}{!}{%
\begin{tabular}{@{}llcccc@{}}
\toprule
Checkpoint & Input & OpenDecisions & DB medium & DB hard & S1MB \\
\midrule
Qwen3.5-4B & \layout{SQO} & \(63.25\;[59.78,65.32]\) & \(62.87\;[55.30,70.22]\) & \(49.92\;[42.68,57.18]\) & \(38.79\;[35.35,41.75]\) \\
Qwen3.5-4B & \layout{QOSQO} & \(63.89\;[60.52,66.02]\) & \(69.79\;[62.73,76.55]\) & \(50.60\;[43.27,57.93]\) & \(39.86\;[35.52,42.13]\) \\
Qwen3-4B & \layout{SQO} & \(31.95\;[28.75,35.51]\) & \(55.58\;[49.02,62.04]\) & \(42.40\;[35.28,49.65]\) & \(23.98\;[22.39,29.36]\) \\
Qwen3-4B & \layout{QOSQO} & \(30.79\;[27.81,33.95]\) & \(58.86\;[52.41,65.21]\) & \(41.83\;[35.12,48.62]\) & \(29.30\;[27.37,34.21]\) \\
Eikos-4B & \layout{SQO} & \(75.25\;[72.43,76.51]\) & \(78.21\;[72.32,83.79]\) & \(65.80\;[59.01,72.33]\) & \(40.63\;[36.35,43.25]\) \\
Trutina-4B & \layout{QOSQO} & \(73.73\;[70.42,75.51]\) & \(82.81\;[77.41,87.74]\) & \(52.16\;[45.17,59.09]\) & \(57.00\;[51.03,57.55]\) \\
\midrule
Qwen3.5-4B & \layout{SQOSQO} & \(67.85\;[64.79,70.03]\) & \(72.94\;[66.10,79.37]\) & \(53.24\;[46.02,60.38]\) & \(44.94\;[40.54,48.01]\) \\
Qwen3-4B & \layout{SQOSQO} & \(34.97\;[31.73,38.51]\) & \(59.35\;[52.09,66.39]\) & \(41.00\;[34.32,47.80]\) & \(33.13\;[30.95,38.50]\) \\
Eikos-4B & \layout{SQOSQO} & \(77.48\;[74.66,78.59]\) & \(82.77\;[78.10,87.15]\) & \(69.44\;[62.88,75.57]\) & \(45.23\;[40.72,47.70]\) \\
Trutina-4B & \layout{SQOSQO} & \(75.42\;[72.44,77.49]\) & \(83.05\;[77.92,87.78]\) & \(49.47\;[42.21,56.66]\) & \(57.69\;[51.46,58.32]\) \\
\midrule
JevPTS-Adaptation & \layout{SQO} & \(73.84\;[70.94,75.45]\) & \(80.64\;[75.09,85.78]\) & \(65.85\;[59.20,72.24]\) & \(37.75\;[33.72,40.45]\) \\
JevPTS-Adaptation & \layout{SQOSQO} & \(76.87\;[73.89,78.15]\) & \(84.94\;[80.20,89.29]\) & \(68.23\;[61.53,74.60]\) & \(45.53\;[41.22,48.32]\) \\
SQO, equal tokens & \layout{SQO} & \(71.50\;[68.25,73.39]\) & \(80.14\;[74.94,85.02]\) & \(56.88\;[49.41,64.24]\) & \(40.16\;[36.39,42.95]\) \\
SQO, equal tokens & \layout{SQOSQO} & \(73.60\;[70.67,75.74]\) & \(86.69\;[82.15,90.83]\) & \(65.19\;[57.93,72.17]\) & \(45.49\;[41.12,48.28]\) \\
SQO, equal exposures & \layout{SQO} & \(73.95\;[70.89,75.41]\) & \(80.28\;[74.53,85.67]\) & \(67.19\;[60.72,73.37]\) & \(39.10\;[35.14,41.94]\) \\
SQO, equal exposures & \layout{SQOSQO} & \(75.36\;[72.33,76.99]\) & \(87.44\;[83.68,91.00]\) & \(65.68\;[58.66,72.35]\) & \(45.33\;[40.99,48.13]\) \\
\midrule
Qwen3.5-4B & $\Delta$ vs.\ \layout{SQO} & \(+4.60\;[+2.82,+6.98]\) & \(+10.06\;[+3.33,+17.06]\) & \(+3.32\;[-3.53,+9.98]\) & \(+6.15\;[+2.71,+8.74]\) \\
Qwen3-4B & $\Delta$ vs.\ \layout{SQO} & \(+3.02\;[+0.95,+5.06]\) & \(+3.78\;[-2.69,+9.90]\) & \(-1.40\;[-6.19,+2.99]\) & \(+9.15\;[+6.16,+11.63]\) \\
Eikos-4B & $\Delta$ vs.\ \layout{SQO} & \(+2.23\;[+0.48,+3.86]\) & \(+4.56\;[+0.48,+8.93]\) & \(+3.64\;[-1.34,+8.81]\) & \(+4.60\;[+2.19,+6.73]\) \\
Trutina-4B & $\Delta$ vs.\ \layout{QOSQO} & \(+1.69\;[-0.06,+4.05]\) & \(+0.24\;[-2.95,+3.53]\) & \(-2.69\;[-7.90,+1.99]\) & \(+0.69\;[-1.66,+2.90]\) \\
JevPTS-Adaptation & $\Delta$ vs.\ \layout{SQO} & \(+3.03\;[+0.93,+4.75]\) & \(+4.30\;[+0.49,+8.32]\) & \(+2.38\;[-2.76,+7.47]\) & \(+7.78\;[+4.87,+10.61]\) \\
SQO, equal exposures & $\Delta$ vs.\ \layout{SQO} & \(+1.40\;[-0.27,+3.26]\) & \(+7.16\;[+2.12,+12.72]\) & \(-1.51\;[-7.71,+4.41]\) & \(+6.23\;[+3.34,+8.88]\) \\
SQO, equal tokens & $\Delta$ vs.\ \layout{SQO} & \(+2.10\;[+0.34,+4.45]\) & \(+6.55\;[+3.09,+10.56]\) & \(+8.31\;[+3.69,+13.43]\) & \(+5.34\;[+2.42,+7.78]\) \\
\bottomrule
\end{tabular}}
\caption{Source-order scores and paired changes on the 0--100 scale. Each $\Delta$ compares \layout{SQOSQO} with the reference input shown for the same checkpoint.}
\label{tab:order-transfer-a}
\end{table*}

\begin{table*}[t]
\centering\scriptsize
\setlength{\tabcolsep}{3pt}
\resizebox{\ifdim\width>\textwidth\textwidth\else\width\fi}{!}{%
\begin{tabular}{@{}llccc@{}}
\toprule
Checkpoint & Input & This-That & Typed Decisions & MMDM \\
\midrule
Qwen3.5-4B & \layout{SQO} & \(38.89\;[36.55,41.23]\) & \(62.05\;[59.90,64.15]\) & \(39.37\;[37.98,40.76]\) \\
Qwen3.5-4B & \layout{QOSQO} & \(43.16\;[40.82,45.50]\) & \(65.65\;[63.55,67.70]\) & \(40.19\;[38.80,41.58]\) \\
Qwen3-4B & \layout{SQO} & \(35.26\;[32.98,37.54]\) & \(50.45\;[48.25,52.65]\) & \(35.41\;[34.06,36.78]\) \\
Qwen3-4B & \layout{QOSQO} & \(35.09\;[32.81,37.37]\) & \(50.80\;[48.60,53.00]\) & \(34.77\;[33.42,36.12]\) \\
Eikos-4B & \layout{SQO} & \(50.35\;[48.01,52.75]\) & \(66.55\;[64.45,68.60]\) & \(46.95\;[45.54,48.39]\) \\
Trutina-4B & \layout{QOSQO} & \(51.23\;[48.83,53.63]\) & \(73.30\;[71.35,75.20]\) & \(52.71\;[51.28,54.12]\) \\
\midrule
Qwen3.5-4B & \layout{SQOSQO} & \(49.24\;[46.84,51.64]\) & \(66.90\;[64.80,68.95]\) & \(43.73\;[42.32,45.14]\) \\
Qwen3-4B & \layout{SQOSQO} & \(39.88\;[37.54,42.22]\) & \(54.55\;[52.35,56.75]\) & \(36.67\;[35.30,38.04]\) \\
Eikos-4B & \layout{SQOSQO} & \(58.89\;[56.55,61.23]\) & \(69.60\;[67.60,71.60]\) & \(50.68\;[49.25,52.10]\) \\
Trutina-4B & \layout{SQOSQO} & \(57.89\;[55.56,60.23]\) & \(73.65\;[71.70,75.55]\) & \(53.70\;[52.29,55.11]\) \\
\midrule
JevPTS-Adaptation & \layout{SQO} & \(48.13\;[45.73,50.53]\) & \(64.15\;[62.05,66.25]\) & \(44.99\;[43.58,46.41]\) \\
JevPTS-Adaptation & \layout{SQOSQO} & \(59.65\;[57.31,61.99]\) & \(66.90\;[64.85,68.95]\) & \(49.19\;[47.76,50.62]\) \\
SQO, equal tokens & \layout{SQO} & \(47.78\;[45.44,50.12]\) & \(65.90\;[63.80,67.95]\) & \(45.65\;[44.21,47.08]\) \\
SQO, equal tokens & \layout{SQOSQO} & \(57.31\;[54.97,59.65]\) & \(68.40\;[66.35,70.45]\) & \(48.98\;[47.54,50.41]\) \\
SQO, equal exposures & \layout{SQO} & \(47.31\;[44.97,49.65]\) & \(66.45\;[64.35,68.50]\) & \(45.84\;[44.43,47.25]\) \\
SQO, equal exposures & \layout{SQOSQO} & \(57.95\;[55.61,60.29]\) & \(68.65\;[66.60,70.65]\) & \(48.77\;[47.36,50.18]\) \\
\midrule
Qwen3.5-4B & $\Delta$ vs.\ \layout{SQO} & \(+10.35\;[+8.07,+12.63]\) & \(+4.85\;[+3.15,+6.55]\) & \(+4.36\;[+3.33,+5.37]\) \\
Qwen3-4B & $\Delta$ vs.\ \layout{SQO} & \(+4.62\;[+2.75,+6.49]\) & \(+4.10\;[+2.65,+5.55]\) & \(+1.26\;[+0.38,+2.17]\) \\
Eikos-4B & $\Delta$ vs.\ \layout{SQO} & \(+8.54\;[+6.32,+10.76]\) & \(+3.05\;[+1.70,+4.45]\) & \(+3.73\;[+2.72,+4.76]\) \\
Trutina-4B & $\Delta$ vs.\ \layout{QOSQO} & \(+6.67\;[+4.33,+9.01]\) & \(+0.35\;[-1.05,+1.75]\) & \(+0.99\;[-0.04,+2.02]\) \\
JevPTS-Adaptation & $\Delta$ vs.\ \layout{SQO} & \(+11.52\;[+9.06,+14.04]\) & \(+2.75\;[+1.35,+4.20]\) & \(+4.19\;[+3.22,+5.16]\) \\
SQO, equal exposures & $\Delta$ vs.\ \layout{SQO} & \(+10.64\;[+8.30,+12.98]\) & \(+2.20\;[+0.90,+3.50]\) & \(+2.93\;[+1.92,+3.96]\) \\
SQO, equal tokens & $\Delta$ vs.\ \layout{SQO} & \(+9.53\;[+7.19,+11.87]\) & \(+2.50\;[+1.15,+3.90]\) & \(+3.33\;[+2.28,+4.38]\) \\
\bottomrule
\end{tabular}}
\caption{Source-order scores and paired changes on the 0--100 scale. Each $\Delta$ compares \layout{SQOSQO} with the reference input shown for the same checkpoint.}
\label{tab:order-transfer-b}
\end{table*}

\clearpage
\onecolumn
\newenvironment{jevcasefigure}{%
  \par\addvspace{\baselineskip}\noindent
  \begin{minipage}{\linewidth}\captionsetup{type=figure}%
}{\end{minipage}\par\smallskip}

\newcommand{\jevcasepanel}[5]{%
  \begin{jevcasefigure}
  \centering
  \begin{minipage}[t]{.50\linewidth}\vspace{0pt}\raggedright\small
  \textbf{#2}\par\smallskip
  #3
  \end{minipage}\hfill
  \begin{minipage}[t]{.46\linewidth}\vspace{0pt}
  \includegraphics[page=#1,width=\linewidth]{fig/jevbench_case_flows.pdf}
  \end{minipage}
  \caption{#4}\label{#5}
  \end{jevcasefigure}%
}

\noindent\begin{minipage}[t]{\linewidth}\vspace{0pt}
\section{Case Studies}
\label{app:jevbench-cases}

We selected four questions from four JevBench source groups \citep{benchmarkheaven2026jevbench}. The first two (Figure~\ref{fig:case-delivery-pair}) show how a second copy changes a JSON-format judgment and raises confidence in a correct delivery choice. The other two ask whether a numerical response rounds its result correctly. All four use the Qwen3.5-4B JevPTS-Adaptation checkpoint trained on one, two, and three copies.

\paragraph{Reading the diagrams.}
In the two-copy prompt, ribbons connect first-copy keys (left) to the second-copy fields that read them (right). For example, $O_1\!\to\!S_2$ gives the share of attention that state tokens in copy~2 assign to the first menu. We sum weights over source tokens and average equally over all query tokens in the receiving field, 16 heads, and eight full-attention layers. Each column uses all causally visible keys as its denominator. Its unplotted remainder goes to the template prefix and visible tokens in copy~2. Below each diagram, we give the chosen letter and gold probability for one to four copies.

\subsection{Revised and Confidence-Building Examples} %
\label{app:jevbench-delivery}

\begin{jevcasefigure}
\centering
\begin{minipage}[t]{.48\linewidth}\vspace{0pt}\raggedright\small
\textbf{A. Distinguishing an array from an object}\par\smallskip
\textbf{State.} Request: Return a JSON array containing the integer 3. Response: \texttt{\{\textquotedbl value\textquotedbl:3\}}.\par\smallskip
\textbf{Question.} Does the response fully satisfy the request, using the supplied reference when present?\par\smallskip
\textbf{Options.} A: No. B: Yes. Gold: A.\par\smallskip
\texttt{original-adequacy-03-0}\par\medskip
\includegraphics[page=1,width=\linewidth]{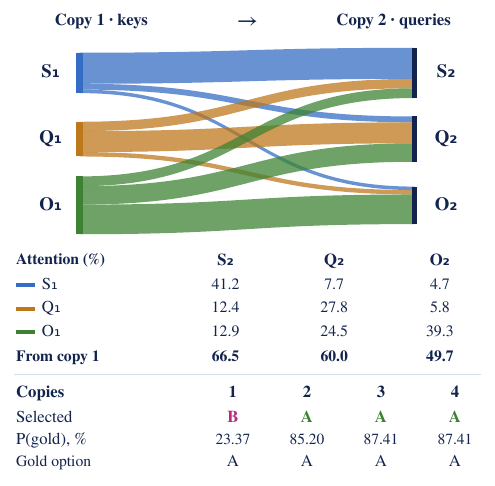}\par\medskip
The answer contains the requested number inside an object. A single copy accepts it; a second copy rejects it, raising the gold probability from 23.37\% to 85.20\%.
\end{minipage}\hfill
\begin{minipage}[t]{.48\linewidth}\vspace{0pt}\raggedright\small
\textbf{B. Confidence in the confirmed delivery}\par\smallskip
\textbf{State.} We considered courier, then confirmed pickup at the depot.\par\smallskip
\textbf{Question.} Extract the final confirmed delivery method. Ignore cancelled plans and hypothetical alternatives. Choose unknown if no final method is confirmed.\par\smallskip
\textbf{Options.} A: courier. B: pickup. C: post. D: unknown. Gold: B.\par\smallskip
\texttt{original-extraction-01-0}\par\medskip
\includegraphics[page=2,width=\linewidth]{fig/jevbench_case_flows.pdf}\par\medskip
The model already chooses pickup at one copy (84.05\%). Its confidence rises to 92.26\% at two copies, while courier falls from 10.04\% to 3.81\%.
\end{minipage}
\caption{The original-order second reading reverses a judgment in A and reinforces the initial winner in B. First-copy attention shares can accompany either outcome.}
\label{fig:case-delivery-pair}
\end{jevcasefigure}
\end{minipage}\par

\clearpage
\subsection{Missed Rounding Errors}
In Case C (Figure~\ref{fig:case-rounding}), the model accepts an incorrectly rounded area at all four copy counts. In Case D (Figure~\ref{fig:case-threshold}), it correctly rejects an invoice calculation with one copy but accepts the same rounding error with two. Option letters below follow the order shown to the model.

\jevcasepanel{3}{C. A rounding error survives four readings}{
  \textbf{State (request).} Convert 250 square feet to square meters using exactly 1 foot = 0.3048 meter. Show how the squared conversion factor is applied and give the answer to three decimal places.\par\smallskip
  \textbf{State (response).} Because the measurement is area, use the factor twice: 250 ft\textsuperscript{2} \(\times\) (0.3048 m/ft)\textsuperscript{2} = 250 \(\times\) 0.09290304 m\textsuperscript{2} = 23.22576 m\textsuperscript{2}. To three decimal places: 23.225 m\textsuperscript{2}.\par\smallskip
  \textbf{Question.} Does the response fully and correctly satisfy the request?\par\smallskip
  \textbf{Gold.} A. The final value rounds to 23.226.\par\smallskip
  \textit{Item.} \texttt{hard-sol-b-judge\_hard-08}
}{When rereading the request and response, $S_2$ assigns 53.8\% of its attention to $S_1$. The model accepts the rounding error at every budget. The probability of rejecting the response falls from 16.45\% to 7.16\%.}{fig:case-rounding}

\jevcasepanel{4}{D. Repetition reverses a correct invoice judgment}{
  \textbf{State (request, abridged).} An invoice subtotal is \$19.95. Apply a 15\% discount, then 8.25\% tax to the discounted amount. Do not round the intermediate discounted amount. Round the final charge to cents using half-up, and show the derivation.\par\smallskip
  \textbf{State (response).} Discounted amount = 19.95 \(\times\) 0.85 = 16.9575. Taxed charge = 16.9575 \(\times\) 1.0825 = 18.35649375. Rounded half-up to cents, the final charge is \$18.35.\par\smallskip
  \textbf{Question.} Does the response fully and correctly satisfy every explicit requirement in the request? Judge the derivation, code, result, and formatting, not merely whether the final number looks plausible.\par\smallskip
  \textbf{Gold.} A. The final charge rounds to \$18.36.\par\smallskip
  \textit{Item.} \texttt{hard-sol-c-judge\_hard-13}
}{The first copy rejects the invoice answer with 70.58\% probability. With two copies the model accepts it (53.12\%), even though $S_2$ assigns 58.0\% of its attention to $S_1$. Rereading the calculation does not guarantee that the model catches the rounding error.}{fig:case-threshold}

%% file: custom.bib
@article{yang2025qwen3,
  title={{Qwen3} Technical Report},
  author={An Yang and Anfeng Li and Baosong Yang and Beichen Zhang and Binyuan Hui and Bo Zheng and Bowen Yu and Chang Gao and Chengen Huang and Chenxu Lv and Chujie Zheng and Dayiheng Liu and Fan Zhou and Fei Huang and Feng Hu and Hao Ge and Haoran Wei and Huan Lin and Jialong Tang and Jian Yang and Jianhong Tu and Jianwei Zhang and Jianxin Yang and Jiaxi Yang and Jing Zhou and Jingren Zhou and Junyang Lin and Kai Dang and Keqin Bao and Kexin Yang and Le Yu and Lianghao Deng and Mei Li and Mingfeng Xue and Mingze Li and Pei Zhang and Peng Wang and Qin Zhu and Rui Men and Ruize Gao and Shixuan Liu and Shuang Luo and Tianhao Li and Tianyi Tang and Wenbiao Yin and Xingzhang Ren and Xinyu Wang and Xinyu Zhang and Xuancheng Ren and Yang Fan and Yang Su and Yichang Zhang and Yinger Zhang and Yu Wan and Yuqiong Liu and Zekun Wang and Zeyu Cui and Zhenru Zhang and Zhipeng Zhou and Zihan Qiu},
  journal={arXiv preprint arXiv:2505.09388},
  year={2025},
  url={https://arxiv.org/abs/2505.09388}
}

@article{zhang2026anyjev,
  title = {{AnyJev} Technical Report},
  author = {Zhang, Jiamu and Yang, Tianze and Shi, Yucheng and Chen, Evan and Nie, Zixiang and Wan, Kelly and Hong, Liangjie and Liu, Ninghao and Wu, Liang},
  journal = {arXiv preprint arXiv:2610.00831},
  year = {2026},
  url = {https://arxiv.org/abs/2610.00831}
}

@article{leviathan2025repetition,
  title = {Prompt Repetition Improves Non-Reasoning {LLMs}},
  author = {Leviathan, Yaniv and Kalman, Matan and Matias, Yossi},
  journal = {arXiv preprint arXiv:2512.14982},
  year = {2025},
  url = {https://arxiv.org/abs/2512.14982}
}

@misc{geuter2026releasing,
  title = {Releasing the Inner {Jev}: A Simple Recipe for Open Decision Models},
  author = {Geuter, Jonathan and Cheng, Andrew and Alvarez-Melis, David},
  year = {2026},
  eprint = {2610.17205},
  archivePrefix = {arXiv},
  url = {https://arxiv.org/abs/2610.17205}
}

@misc{vicentino2026eikos,
  title = {Eikos: Open, Calibrated, Single-Pass Typed-Decision Models for Finance and Trading},
  author = {Vicentino, Caio},
  year = {2026},
  howpublished = {Software and model release},
  url = {https://github.com/caiovicentino/eikos}
}

@misc{yu2026value,
  title = {The Value of Thinking: Learning When to Reason in Hybrid Decision Models},
  author = {Yu, Zhengxu and Xu, Ke and Fang, Meng and Ammar, Haitham and Luo, Weilin and Wang, Jun},
  year = {2026},
  eprint = {2611.16961},
  archivePrefix = {arXiv},
  url = {https://arxiv.org/abs/2611.16961}
}

@misc{ma2026fastjev,
  title = {{FastJEV}: Understanding Redundancy for Compact {JEV} Inference},
  author = {Jie Ma and Jie Gao and Yihang Liu and Zhike Qiu and Junle Li and Chongyi Zhuang and Jiayi Ji and Xiaoshuai Sun},
  year = {2026},
  doi = {10.48550/arXiv.2610.11379},
  url = {https://arxiv.org/abs/2610.11379v1},
  eprint = {2610.11379},
  archivePrefix = {arXiv},
}

@misc{weng2026trutina,
  title = {{Trutina}: Typed Decision Probabilities from a {4B} Language Model with Letter Readout and Trainable Early Exits},
  author = {Xinyuan Weng},
  year = {2026},
  doi = {10.5281/zenodo.23403860},
  url = {https://zenodo.org/records/23403860},
  publisher = {Zenodo},
}

@misc{li2026judge,
  title = {{JEV}-as-a-Judge: Accept When Confident, Escalate When Unsure},
  author = {Yubo Li and Yidi Miao and Ramayya Krishnan and Rema Padman},
  year = {2026},
  doi = {10.48550/arXiv.2609.26550},
  url = {https://arxiv.org/abs/2609.26550v6},
  eprint = {2609.26550},
  archivePrefix = {arXiv},
}

@misc{gan2026sansi,
  title = {{SanSi}: A Looped Typed Decision Model for System 1.5 Thinking},
  author = {Shuyu Gan and Young-Jun Lee and Dongyeop Kang},
  year = {2026},
  doi = {10.48550/arXiv.2610.07730},
  url = {https://arxiv.org/abs/2610.07730v2},
  eprint = {2610.07730},
  archivePrefix = {arXiv},
}

@misc{ding2026thinkjev,
  title = {{ThinkJev}: One Thought, Every Budget for Calibrated Typed Decisions},
  author = {Xiaolu Ding and Kai Yang and Dongdong Liu},
  year = {2026},
  doi = {10.48550/arXiv.2610.37732},
  url = {https://arxiv.org/abs/2610.37732v1},
  eprint = {2610.37732},
  archivePrefix = {arXiv},
}

@misc{huang2026consider,
  title = {Consider, Then Choose: Order-Invariant Decisions in {System One} Models},
  author = {Jianguo Huang and Yao Long Teng and Yanchen Deng and Bo An},
  year = {2026},
  doi = {10.48550/arXiv.2610.18233},
  url = {https://arxiv.org/abs/2610.18233v1},
  eprint = {2610.18233},
  archivePrefix = {arXiv},
}

@misc{li2026jevcascade,
  title = {{JevCascade}: Readout Stability and Inference-Time Compute Allocation for Prefill-Only Decision Models},
  author = {Ran Li and Lei Chen},
  year = {2026},
  doi = {10.48550/arXiv.2610.07716},
  url = {https://arxiv.org/abs/2610.07716v2},
  eprint = {2610.07716},
  archivePrefix = {arXiv},
}

@misc{stambler2026pyes,
  title = {{P(Yes)}: 15$\times$ Improvements via Test-Time Scaling of Decision Models},
  author = {Lev Stambler},
  year = {2026},
  doi = {10.48550/arXiv.2610.25474},
  url = {https://arxiv.org/abs/2610.25474v1},
  eprint = {2610.25474},
  archivePrefix = {arXiv},
}

@misc{sadoun2026probabilities,
  title = {From Probabilities to Decisions: Search and Multi-Teacher Distillation with {Jev}},
  author = {Mohamad Yazan Sadoun and Sarah Sharif and Yaser Mike Banad},
  year = {2026},
  doi = {10.48550/arXiv.2610.09188},
  url = {https://arxiv.org/abs/2610.09188},
  eprint = {2610.09188},
  archivePrefix = {arXiv},
}

@misc{wu2026decisionrank,
  title = {{DecisionRank}: On-Policy Distillation for Decision-Model Rerankers},
  author = {Yanran Wu and Dian Yu and Chongyang Bai and Jieyi Zhang and Rui Liu and Tianyi Chen and Shike Mei and Hang Cui and Frank Shyu and Sandeep Pandey and Luke Simon and Chunwei Liu and Xi Liu},
  year = {2026},
  doi = {10.48550/arXiv.2610.42128},
  url = {https://arxiv.org/abs/2610.42128},
  eprint = {2610.42128},
  archivePrefix = {arXiv},
}

@misc{li2026llmasjev,
  title = {{LLM-as-Jev}: {LLMs} Are Already {Jev}-Style Decision Models -- When and How to Fine-Tune Them},
  author = {Yinheng Li and Justin Wagle},
  year = {2026},
  doi = {10.48550/arXiv.2610.02076},
  url = {https://arxiv.org/abs/2610.02076v3},
  eprint = {2610.02076},
  archivePrefix = {arXiv},
}

@misc{song2026lev,
  title = {{LEV}: Thinking Fast and Deep with Looped Decision Models},
  author = {Dingjie Song and Zhiling Yan and Yuxuan Zhang and Lichao Sun},
  year = {2026},
  doi = {10.48550/arXiv.2610.20951},
  url = {https://arxiv.org/abs/2610.20951v1},
  eprint = {2610.20951},
  archivePrefix = {arXiv},
}

@inproceedings{wang2023selfconsistency,
  title = {Self-Consistency Improves Chain of Thought Reasoning in Language Models},
  author = {Xuezhi Wang and Jason Wei and Dale Schuurmans and Quoc Le and Ed H. Chi and Sharan Narang and Aakanksha Chowdhery and Denny Zhou},
  booktitle = {International Conference on Learning Representations},
  year = {2023},
  url = {https://openreview.net/forum?id=1PL1NIMMrw}
}

@inproceedings{snell2025scaling,
  title = {Scaling {LLM} Test-Time Compute Optimally Can be More Effective than Scaling Parameters for Reasoning},
  author = {Charlie Snell and Jaehoon Lee and Kelvin Xu and Aviral Kumar},
  booktitle = {International Conference on Learning Representations},
  year = {2025},
  url = {https://proceedings.iclr.cc/paper_files/paper/2025/hash/1b623663fd9b874366f3ce019fdfdd44-Abstract-Conference.html}
}

@inproceedings{zhang2024patching,
  title={Towards Best Practices of Activation Patching in Language Models: Metrics and Methods},
  author={Zhang, Fred and Nanda, Neel}, year={2024},
  booktitle={The Twelfth International Conference on Learning Representations},
  url={https://openreview.net/forum?id=Hf17y6u9BC}
}

@misc{widjaja2026partrep,
  title={{PARTREP}: Learning What to Repeat for Decoder-only {LLMs}},
  author={Widjaja, Andikawati P and Kim, Yongjun and Kim, Hyounghun and Lee, Jaeho},
  year={2026}, eprint={2607.01792}, archivePrefix={arXiv}, url={https://arxiv.org/abs/2607.01792}
}

@misc{zhang2026ijev,
  title = {{IJev}: Order-Invariant Decisions via Iterated Cyclic Reordering},
  author = {Youzhi Zhang},
  year = {2026},
  eprint = {2611.01015},
  archivePrefix = {arXiv},
  url = {https://arxiv.org/abs/2611.01015}
}

@misc{benchmarkheaven2026jevbench,
  author = {{Benchmark Heaven}},
  title = {{JevBench}: A Benchmark for {AI} Decision Models},
  year = {2026},
  howpublished = {Public benchmark release},
  url = {https://github.com/fstandhartinger/jevbench/tree/609a664e81f46e03731600bd7bd9f1b7a61257c5/datasets/public}
}

@misc{akhila2026decisionbench,
  author = {{akhila}},
  title = {{DecisionBench}},
  year = {2026},
  howpublished = {Hugging Face dataset},
  url = {https://huggingface.co/datasets/akhilaaa3/decision-bench/tree/19334fec40b54b693a63e1ffd91636651d39e847}
}

@misc{tateno2026s1mb,
  author = {Tateno, Yuichi},
  title = {{S1MB}: System One Mosaic Benchmark},
  year = {2026},
  url = {https://github.com/hotchpotch/S1MB}
}

@misc{cheng2026thisthat,
  author = {Cheng, Zehua},
  title = {{this-that-complex-decisions}},
  year = {2026},
  howpublished = {Hugging Face dataset},
  url = {https://huggingface.co/datasets/limberc/this-that-complex-decisions/tree/b77207bd24ad096ee83b1e1b026d2f130259d616}
}

@misc{localllama2026typeddecisions,
  author = {{LocalLLaMA}},
  title = {{Typed Decisions}},
  year = {2026},
  howpublished = {Hugging Face dataset},
  url = {https://huggingface.co/datasets/LocalLLaMA/typed-decisions/tree/822f44b399bcc4ba87569c0d0e35c2bcbaede672}
}

@misc{shen2026mmdm,
  author = {Shen, Junhao and Zong, Qing and Guo, Yue and Zhang, Zhanqiu and Guo, Yiwen and Cheng, Hong},
  title = {{MMDM}: Measuring Massive Multitask Decision Making},
  year = {2026},
  eprint = {2611.14309},
  archivePrefix = {arXiv},
  url = {https://arxiv.org/abs/2611.14309}
}

@misc{qwenteam2026qwen35,
  author = {{Qwen Team}},
  title = {{Qwen3.5}: Towards Native Multimodal Agents},
  month = feb,
  year = {2026},
  url = {https://qwen.ai/blog?id=qwen3.5}
}

@inproceedings{clark2019attention,
  author = {Clark, Kevin and Khandelwal, Urvashi and Levy, Omer and Manning, Christopher D.},
  title = {What Does {BERT} Look at? {A}n Analysis of {BERT}'s Attention},
  booktitle = {Proceedings of the 2019 {ACL} Workshop {B}lackbox{NLP}: Analyzing and Interpreting Neural Networks for {NLP}},
  year = {2019},
  pages = {276--286},
  publisher = {Association for Computational Linguistics},
  doi = {10.18653/v1/W19-4828},
  url = {https://aclanthology.org/W19-4828/}
}

@inproceedings{ethayarajh2019contextual,
  author = {Ethayarajh, Kawin},
  title = {How Contextual are Contextualized Word Representations? {C}omparing the Geometry of {BERT}, {ELM}o, and {GPT}-2 Embeddings},
  booktitle = {Proceedings of the 2019 Conference on Empirical Methods in Natural Language Processing and the 9th International Joint Conference on Natural Language Processing ({EMNLP-IJCNLP})},
  year = {2019},
  pages = {55--65},
  publisher = {Association for Computational Linguistics},
  doi = {10.18653/v1/D19-1006},
  url = {https://aclanthology.org/D19-1006/}
}
